\documentclass[10pt,twocolumn,letterpaper]{article}

\usepackage[pagenumbers]{cvpr}

\newcommand{\edit}[1]{#1}
\newcommand{\claimedit}[1]{#1}
\newcommand{\claimdel}[1]{\ignorespaces}
\newcommand{\editdel}[1]{\ignorespaces}

\graphicspath{{./}}

\usepackage{amsmath,amsfonts,bm}

\def\eqref#1{equation~\ref{#1}}

\def\1{\bm{1}}

\DeclareMathAlphabet{\mathsfit}{\encodingdefault}{\sfdefault}{m}{sl}
\SetMathAlphabet{\mathsfit}{bold}{\encodingdefault}{\sfdefault}{bx}{n}

\usepackage[utf8]{inputenc}
\usepackage[T1]{fontenc}
\usepackage{amsfonts}
\usepackage{array}
\usepackage{tabularx}
\newcolumntype{Y}{>{\raggedright\arraybackslash}X}
\usepackage{float}
\usepackage{microtype}
\usepackage{nicefrac}
\usepackage{colortbl}
\usepackage[most]{tcolorbox}
\usepackage{tikz}
\usetikzlibrary{arrows.meta,positioning,calc}
\usepackage{pgfplots}
\pgfplotsset{compat=1.18}
\usepgfplotslibrary{groupplots}
\usepackage{anyfontsize}
\newcommand{\figticks}{\fontsize{6.5}{7.8}\selectfont}
\newcommand{\figlabels}{\fontsize{7.5}{9}\selectfont}
\definecolor{plotnative}{HTML}{FB8083}
\definecolor{plotexternal}{HTML}{00BBF6}
\definecolor{plotpurple}{HTML}{90A1FF}
\definecolor{plotpurpledark}{HTML}{6573C8}
\definecolor{plotgrid}{HTML}{EBE7E3}
\pgfplotsset{
  paperplot/.style={
    tick label style={font=\figticks,text=tablemuted},
    label style={font=\figlabels,text=tableink},
    title style={font=\figlabels\bfseries,text=tableink,yshift=-1mm},
    axis x line*=bottom, axis y line*=left,
    x axis line style={draw=none}, y axis line style={draw=tablemuted,line width=0.5pt},
    xtick style={draw=none}, ytick style={draw=tablemuted,line width=0.5pt}, tick align=outside,
    ymajorgrids, grid style={draw=plotgrid,line width=0.5pt},
    clip=false},
  seriesline/.style 2 args={color=#1,line width=1.5pt,mark=*,mark size=2.3pt,
    mark options={fill=white,draw=#2,line width=1pt,solid}},
  seriesdots/.style={only marks,mark=*,mark size=2.5pt,mark options={fill=white,draw=#1,line width=1.1pt}}}

\definecolor{editblue}{HTML}{1F5FBF}
\ifdefined\edit\else\DeclareRobustCommand{\edit}[1]{{\color{editblue}#1}}\fi
\RequirePackage[normalem]{ulem}
\definecolor{claimpurple}{HTML}{8E24AA}
\ifdefined\claimedit\else\DeclareRobustCommand{\claimedit}[1]{{\color{claimpurple}#1}}\fi
\ifdefined\claimdel\else\DeclareRobustCommand{\claimdel}[1]{{\color{claimpurple}\sout{#1}}}\fi
\definecolor{editorange}{HTML}{E67E22}
\ifdefined\editdel\else\DeclareRobustCommand{\editdel}[1]{{\color{editorange}[#1]}}\fi
\ifdefined\coauthorcheck\else
  \ifdefined\showcoauthorchecks
    \DeclareRobustCommand{\coauthorcheck}[2][]{\leavevmode{\color{red}#2\if\relax\detokenize{#1}\relax\else\ {\footnotesize[Check: #1]}\fi}}
  \else
    \DeclareRobustCommand{\coauthorcheck}[2][]{#2}
  \fi
\fi

\definecolor{takeawayaccent}{HTML}{315B78}
\definecolor{takeawaybackground}{HTML}{F8F5EF}
\definecolor{takeawaypink}{HTML}{FADCDD}
\definecolor{takeawayblue}{HTML}{DCECFA}

\definecolor{tableink}{HTML}{29242D}
\definecolor{tablemuted}{HTML}{716A74}
\definecolor{tablegrid}{HTML}{CFC8C3}
\definecolor{nativedark}{HTML}{C9535B}
\definecolor{externaldark}{HTML}{0087B2}
\definecolor{tablefocus}{HTML}{FDEDED}
\definecolor{tablereference}{HTML}{E6F5FC}
\definecolor{tablegroup}{HTML}{716A74}
\definecolor{groupa}{HTML}{0087B2}
\definecolor{groupb}{HTML}{6573C8}
\definecolor{groupc}{HTML}{4E9A3F}
\newenvironment{papertable}{%
  \small\renewcommand{\arraystretch}{1.1}%
  \setlength{\tabcolsep}{5pt}%
  \setlength{\aboverulesep}{0.5ex}\setlength{\belowrulesep}{0.55ex}%
  \setlength{\heavyrulewidth}{0.9pt}\setlength{\lightrulewidth}{0.4pt}\setlength{\cmidrulewidth}{0.4pt}%
  \color{tableink}%
  \let\paperorigtoprule\toprule\let\paperorigmidrule\midrule
  \let\paperorigbottomrule\bottomrule\let\paperorigcmidrule\cmidrule
  \renewcommand{\toprule}{\arrayrulecolor{tableink}\paperorigtoprule}%
  \renewcommand{\midrule}{\arrayrulecolor{tablegrid}\paperorigmidrule}%
  \renewcommand{\bottomrule}{\arrayrulecolor{tableink}\paperorigbottomrule}%
  \renewcommand{\cmidrule}{\arrayrulecolor{tablegrid}\paperorigcmidrule}%
}{\arrayrulecolor{black}}

\newcommand{\subhead}[1]{{\footnotesize\color{tablemuted}#1}}
\newcommand{\tablegrouprow}[3]{\multicolumn{#2}{@{}l}{\textit{\textcolor{#1}{#3}}}\\}
\newcommand{\maintablerows}{%
  \renewcommand{\arraystretch}{1}%
  \setlength{\extrarowheight}{0pt}%
  \setbox\strutbox\hbox{\vrule height8.75pt depth3.25pt width0pt}%
}
\definecolor{tablebest}{HTML}{FB8083}
\newcommand{\bestcell}[1]{\textcolor{tablebest}{\textbf{#1}}}

\newtcolorbox{takeawaybox}[1]{
  enhanced,
  colback=takeawayblue,
  colframe=takeawayblue,
  coltext=tableink,
  boxrule=0.35pt,
  arc=3mm, outer arc=3mm,
  underlay={\begin{tcbclipinterior}
    \fill[takeawaypink] (interior.south west) rectangle ([xshift=4pt]interior.north west);
  \end{tcbclipinterior}},
  left=3mm, right=3mm, top=1.5mm, bottom=1.5mm,
  before skip=7pt, after skip=7pt,
  before upper={\textbf{\color{tableink}#1}\par\smallskip}
}

\definecolor{cvprblue}{rgb}{0.21,0.49,0.74}
\usepackage[pagebackref,breaklinks,colorlinks,allcolors=cvprblue]{hyperref}

\def\confName{CVPR}
\def\confYear{2027}

\title{How Native Are Native Vision-Language Models?}

\author{%
Yiming Liu$^{1}$\quad Linjie Li$^{2}$\quad Jiawei Gu$^{2}$\quad Shuai Liu$^{3}$\\
Yuhui Zhang$^{4}$\quad Qixin Xu$^{1}$\quad Serena Yeung-Levy$^{4}$\quad Ranjay Krishna$^{2}$\\[0.6em]
{\normalsize $^{1}$Tsinghua University\quad $^{2}$University of Washington\quad
$^{3}$Nanyang Technological University\quad $^{4}$Stanford University}
}

\begin{document}
\maketitle
\begin{abstract}
Native vision-language models (VLMs) feed image patches directly into a language model instead of using a separate vision encoder, but they still trail encoder-based VLMs.
Efforts to close this gap mostly aim to make the language model a better encoder.
We ask whether the gap remains when the two are built from the same weights and data.
In public native VLMs, text reads the image mainly in the middle layers, even in models that encode the image much earlier.
Because these models also differ in data and scale, we build a native and an encoder-based VLM from the same learned layers, parameters and data.
The encoder-based VLM still performs better, and changing how text attends to the image does not close the gap.
Instead, our results point to depth.
The image must be encoded, then processed by the language model and read by text, and each step needs many layers.
When encoding spans most of the layers, too few remain for the other two steps.
Cutting any step short in the encoder-based model brings it back toward the native model.
Future native VLMs should therefore budget depth for all three steps, rather than only improve the encoder.
\end{abstract}
\begin{figure*}[t]
  \centering
  \begin{subfigure}[t]{0.33\linewidth}
    \centering
    \includegraphics[height=33mm]{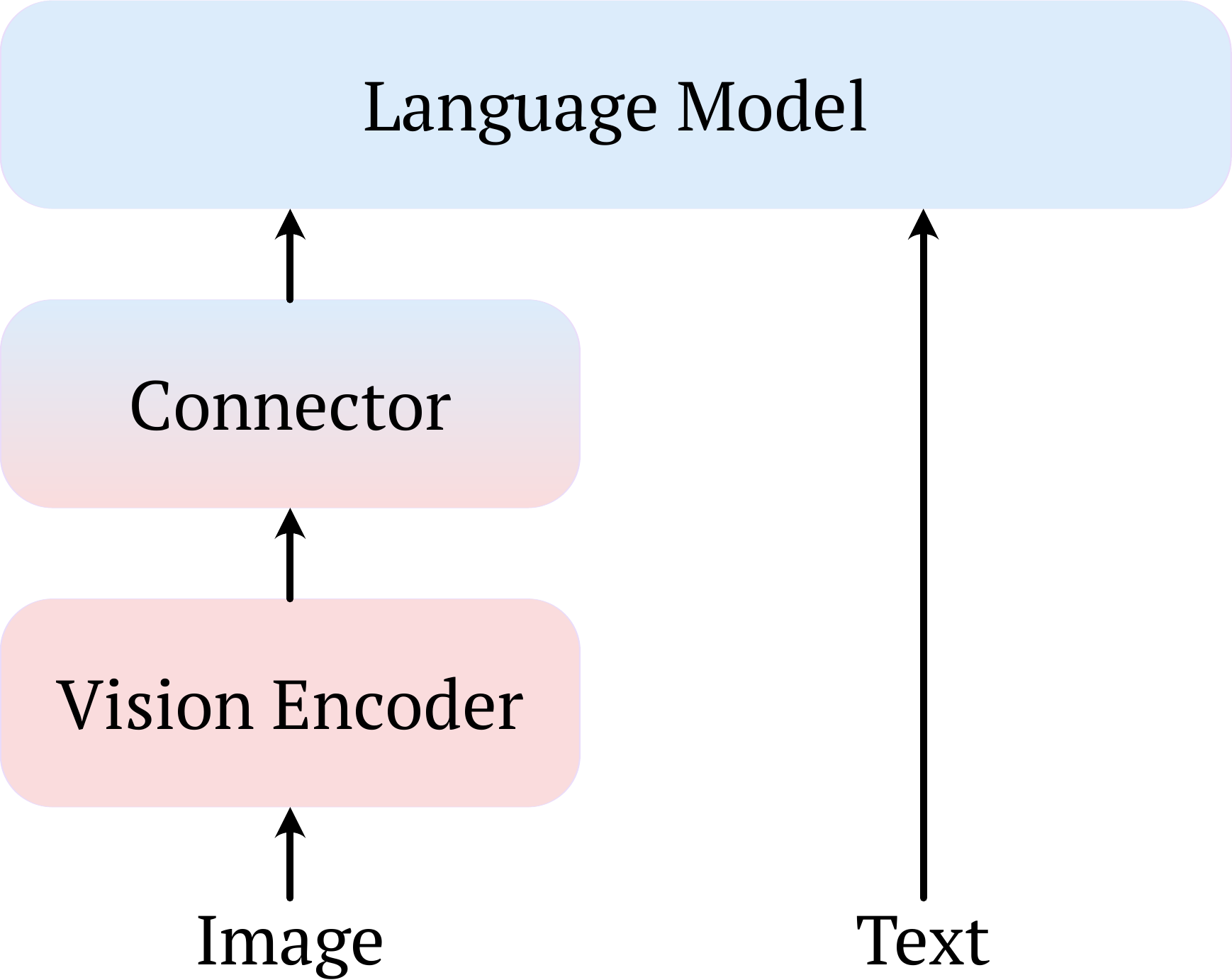}
    \caption{Encoder-based}
  \end{subfigure}\hfill
  \begin{subfigure}[t]{0.33\linewidth}
    \centering
    \includegraphics[height=33mm]{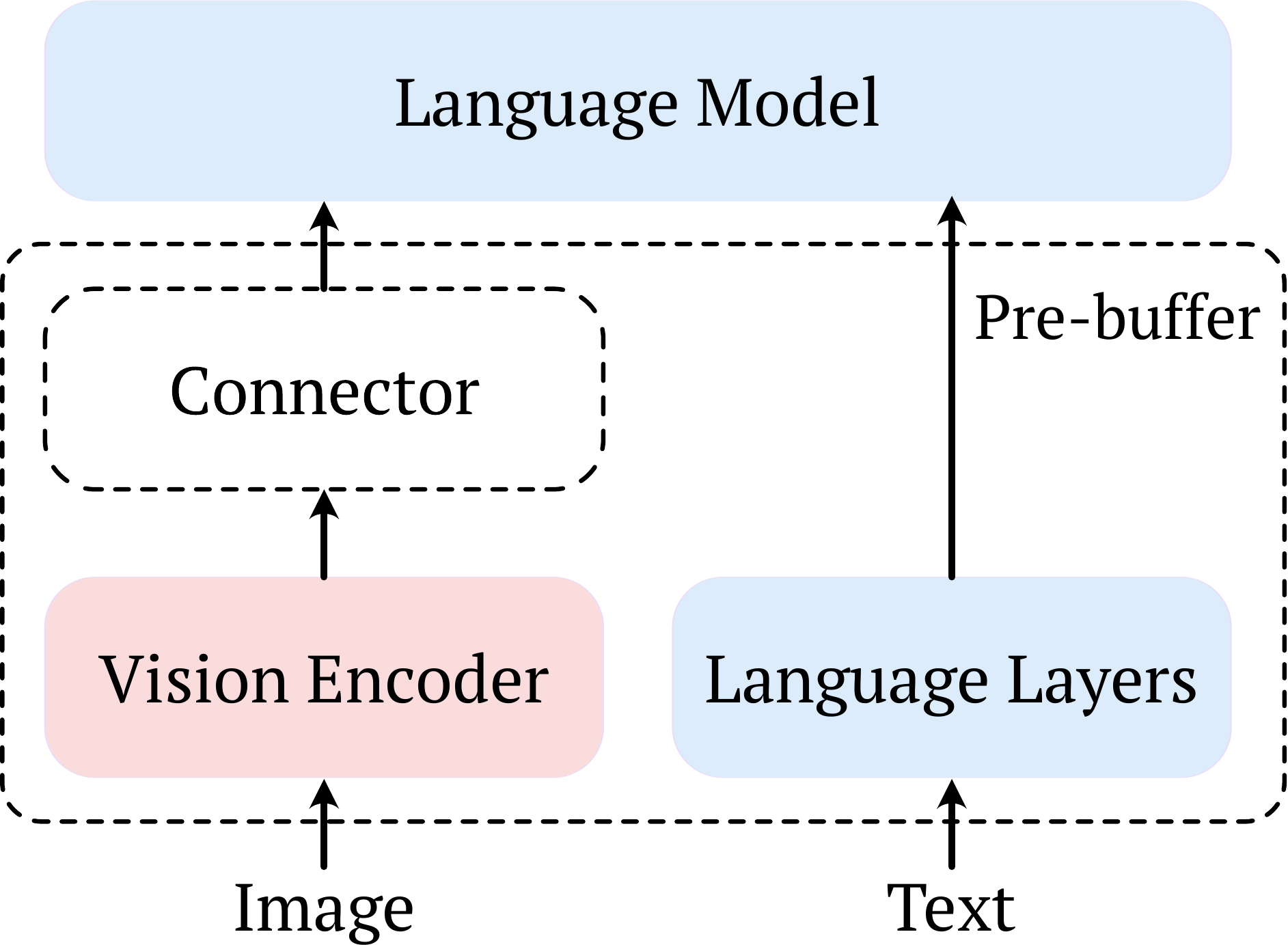}
    \caption{Native with a pre-buffer}
  \end{subfigure}\hfill
  \begin{subfigure}[t]{0.33\linewidth}
    \centering
    \includegraphics[height=33mm]{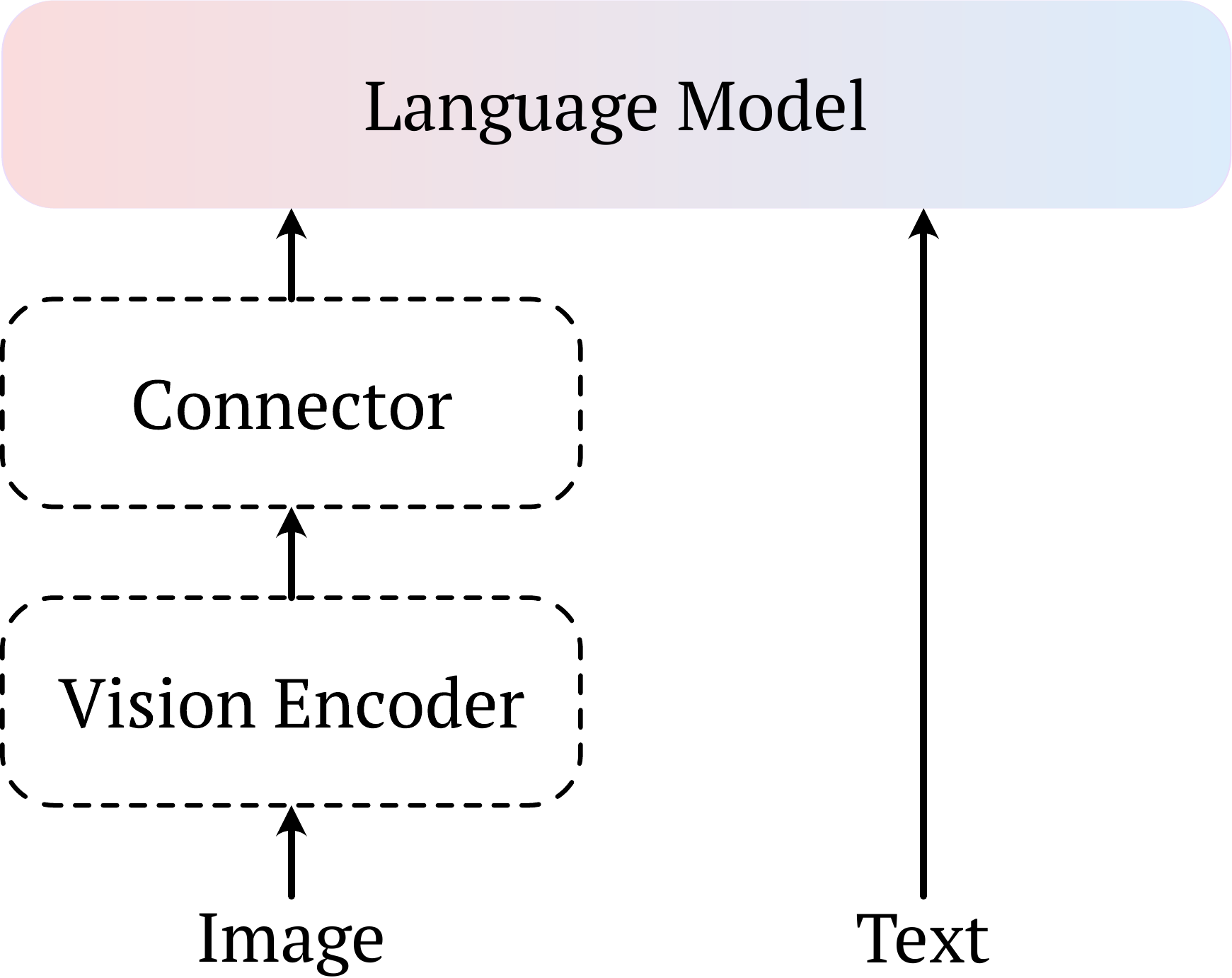}
    \caption{Native without a pre-buffer}
  \end{subfigure}
  \caption{\textbf{Three ways to organize visual encoding and its connection to language.} (a) A separate vision encoder builds image features, and a separate connector maps them into the language model. (b) Native designs with a pre-buffer use it for visual encoding and connect vision to language within the language model. (c) Native designs without a pre-buffer learn both functions within the language model.}
  \label{fig:architecture-overview}
\end{figure*}
\section{Introduction}
\label{sec:intro}

Most vision-language models (VLMs) connect a pretrained vision encoder to a language model~\citep{liu2023llava,li2023blip2,alayrac2022flamingo}.
The encoder turns the image into features~\citep{radford2021clip,tschannen2025siglip,oquab2024dinov2}, and a connector maps them into the input space of the language model.
Native VLMs remove the encoder and the connector and feed image patches directly into the language model (Fig.~\ref{fig:architecture-overview})~\citep{fuyu-8b,chen2024single,diao2024unveiling}.
One network then learns from images and text together.
Because this network handles every input as a sequence of tokens, the same design also extends to video and to joint image understanding and generation~\citep{li2025breaking,liu2026tuna2,diao2026sensenovau1,diao2026sensenovau15}.
Recent native VLMs have narrowed the gap to encoder-based ones, but they often still trail them~\citep{luo2025monointernvl,diao2025evev2,diao2025pixels}.

Most efforts to close this gap aim to make the language model a better encoder.
Native VLMs are trained on more data~\citep{lei2025scalability,shukor2025scaling}, supervised with the features of a pretrained encoder~\citep{diao2024unveiling}, or given image-specific parameters and dedicated encoding blocks~\citep{luo2025monointernvl,diao2025evev2,diao2025pixels}.
If the gap has another cause, more data and better features alone may not close it.
What does a native VLM actually lack?

Without an encoder, the language model must do the encoder's work as well as its own~\citep{lei2025scalability,luo2025monointernvl,diao2025evev2,diao2025pixels}.
It must \emph{encode} the image, turning patches into visual features.
Text must then \emph{read} the image, which in a transformer happens only through attention from text tokens to image tokens.
An encoder-based VLM encodes the image before the language model sees it.
The encoded image then passes through every layer of the language model, just as text does. We call this step the \emph{language processing} of the image.
A native VLM instead encodes the image in the same layers in which text reads it.
We find that what holds a native VLM back is less how well it encodes the image than where it does so.
We first locate encoding and reading in public native VLMs, and then build a native and an encoder-based VLM that differ only in where the image is encoded.

\textbf{Early fusion does not mean early reading. Text reads the image mainly in the middle layers.}
Native VLMs let image and text tokens interact from the first layer, a design called early fusion.
One might expect text to use the image right away.
Yet in public native VLMs, blocking the attention from text to the image hurts their answers most when it covers the middle layers.
This holds even in models whose image tokens reach $90\%$ of their peak ImageNet probe accuracy within the first quarter of the layers.
Public native and encoder-based VLMs, however, also differ in data, scale and training recipe, so comparing them cannot show why native VLMs trail.

\textbf{A native VLM can learn to encode images, but the same layers work better as a separate encoder.}
We therefore build a native and an encoder-based VLM from the same layers, parameters and data.
In every layer of the language model, we give image tokens their own attention projections and train them to reproduce the features of a pretrained vision encoder, with the language weights frozen during this step.
The language model thereby learns to encode the image.
These projections raise the share of correct facts in the native model's captions from $26.9\%$ to $40.3\%$~\citep{liu2026capeval}.
The same layers, run as a separate encoder, reach $47.2\%$.

\textbf{Changing how text attends to the image does not close the gap.}
The remaining gap could lie in how text reads the image.
We keep the image features from degrading, give the image its own share of attention, and let text read image tokens from deeper layers.
Each change does what it was designed to do, yet none closes the gap.

\textbf{Encoding competes with language processing and reading for depth.}
We cut each step short in the encoder-based model (Fig.~\ref{fig:anatomy}).
Halving the visual layers hurts, and so does blocking text from reading the image in the lower half of the language layers.
Letting the encoded image skip this half brings the model almost back to the native one.
When encoding spans most of the layers, too few remain for the other two.

These findings suggest that what a native VLM lacks is not only a better encoder but enough depth for all three steps.
Future native VLMs should budget depth for each, for instance by finishing visual encoding in early layers or in layers placed before the language model, and leaving the remaining layers to language processing and reading.
Our tests, which locate where a model encodes the image and where its text reads it, can guide such designs.
\begin{figure*}[t]
  \centering
  \begin{subfigure}[t]{0.388\linewidth}
    \centering
    \includegraphics[width=\linewidth,trim=0pt 0pt 0pt 2pt,clip]{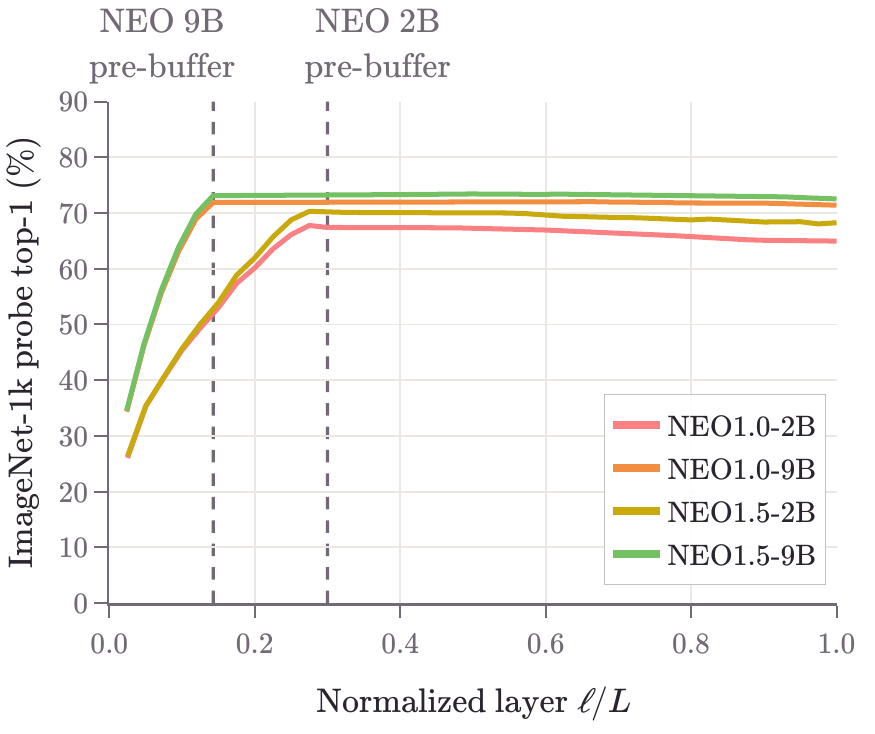}
    \caption{NEO series}
  \end{subfigure}\hfill
  \begin{subfigure}[t]{0.608\linewidth}
    \centering
    \includegraphics[width=\linewidth,trim=0pt 0pt 0pt 2pt,clip]{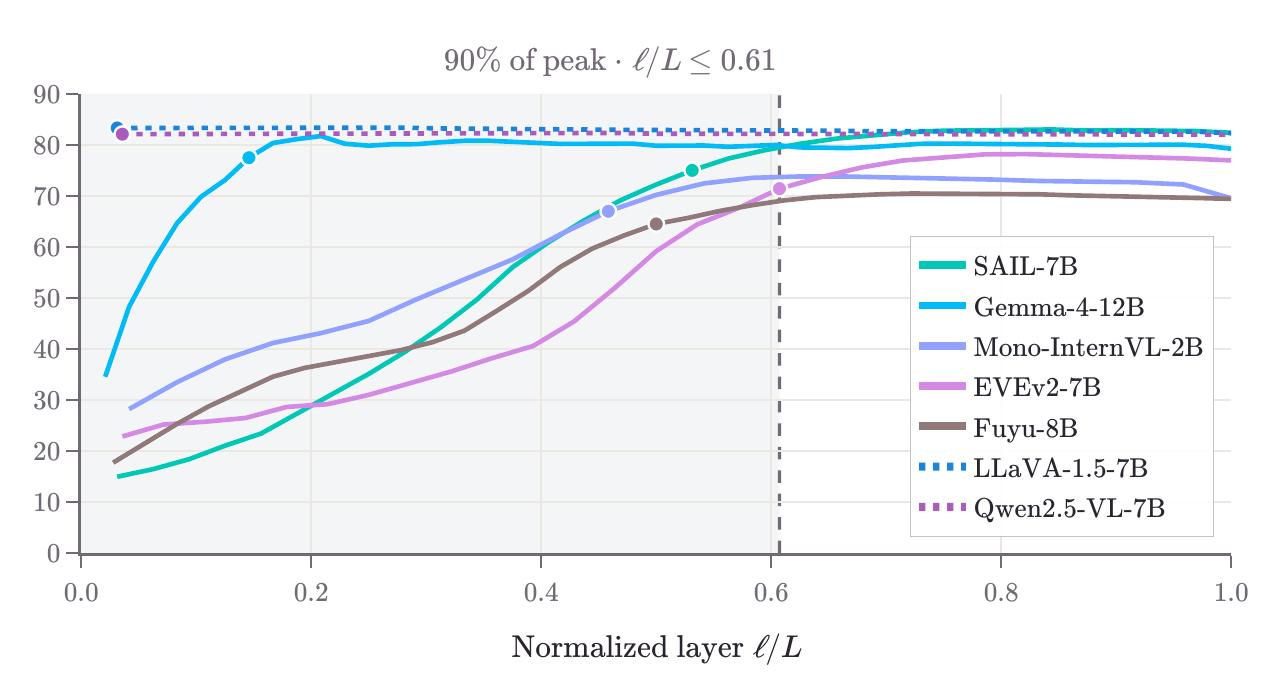}
    \caption{Native models and encoder-based references}
  \end{subfigure}
  \captionsetup{skip=6pt}
  \caption{\textbf{Visual features form at different depths.}
  Each curve shows ImageNet-1K attentive-probe accuracy against normalized depth $\ell/L$.
  (a) NEO models build their features almost entirely inside the pre-buffer, whose end is marked by vertical lines.
  (b) Solid lines show native models without a pre-buffer, and dashed lines show encoder-based VLMs. Dots mark where each native model first reaches $90\%$ of peak accuracy, all by $\ell/L=0.61$, the right edge of the shaded region.}
  \label{fig:layerwise-probe}
\end{figure*}
\section{Related work}
\label{sec:related}

\paragraph{Native vision-language models.}
Native modeling spans encoder-based models pretrained multimodally from the start and encoder-free architectures~\citep{wu2026scaling,han2026towards,an2026toward}.
In this paper, native refers to the encoder-free kind.
NaViL studies the relative sizes of visual and language components under joint training while retaining a vision encoder~\citep{tian2025navil}.
Among encoder-free models, Fuyu, SOLO and SAIL use one set of parameters for image and text~\citep{fuyu-8b,chen2024single,lei2025scalability}, while Mono-InternVL, EVEv2 and VoRA use image-specific parameters or low-rank updates~\citep{luo2025monointernvl,luo2025monointernvl15,diao2025evev2,wang2025vision}.
NEO assigns visual encoding to a pre-buffer, new layers shared by image and text before the pretrained language layers, and then trains the full model jointly~\citep{diao2025pixels,diao2026pixels}.
These designs also extend to video and joint image understanding and generation~\citep{li2025breaking,liu2026tuna2,diao2026sensenovau1,diao2026sensenovau15}.
Controlled studies compare recipes trained from scratch at matched compute.
\citet{shukor2025scaling} find that encoder-free models match encoder-based ones and are slightly ahead at small sizes.
Concurrent work~\citep{brown2026unbundling} finds that encoder-free models trail, and that vision-only parameters inside the language model match a separate encoder when placed in its earliest layers but not when spread over all of them.
The image is then encoded early and still passes through most language layers, which agrees with our findings (Appendix~\ref{app:concurrent}).
Other concurrent work finds that the early layers of encoder-free models such as Gemma-4-12B act as implicit encoders~\citep{harwath2026encoderfree}.
Rather than asking which recipe performs best, we keep the visual layers, parameters and data fixed and ask why the native placement trails.
To answer this, we locate encoding and reading in public models and shorten all three steps in controlled ones.

\paragraph{Learning visual representations.}
Visual encoders learn from image-text contrastive objectives in CLIP and SigLIP or caption prediction in CapPa and GenLIP~\citep{radford2021clip,zhai2023sigmoid,tschannen2025siglip,tschannen2023image,fang2026let}, and from self-supervision on images alone~\citep{oquab2024dinov2}.
Distillation transfers features from one or more vision teachers, as in AM-RADIO, Theia and UNIC~\citep{ranzinger2024amradio,shang2024theia,sariyildiz2024unic}, with results depending on the projector, target normalization and layer supervision~\citep{miles2024understanding,ranzinger2024phis,sariyildiz2024unic}.
Layer-wise probes measure how such representations develop inside a network~\citep{alain2016understanding,hewitt2019structural}.
We distill a vision encoder into the language model and test whether its features are used as well there as in front of it.

\paragraph{Visual information inside language models.}
Prior work examines where and how language models use visual information~\citep{neo2024towards,kaduri2024whats,zhang2024crossmodal,salazar2026pathways,basu2024understanding}, often with attention knockout, which blocks the flow of information between tokens~\citep{geva2023dissecting,zhang2024crossmodal}.
Changing where visual features enter the language model affects performance~\citep{meng2024deepstack,choraria2026deepinsert}, and recursive transformers apply the same weights several times to refine multimodal representations~\citep{xu2026looping}.
Visual information that a model encodes may also be absent from its answers~\citep{fu2025hidden,liu2025seeing}.
We study this gap between encoded and used information in native VLMs with layer-wise probes, attention knockout and controlled comparisons.
\section{ Where do native VLMs encode and read the image? }
\label{sec:understanding}

Native VLMs let text and image tokens interact from the first layer (Fig.~\ref{fig:architecture-overview}).
Does this early fusion also mean that visual encoding and reading develop together from the first layer?
To answer this question, we locate where visual features form with layer-wise probes~\citep{hewitt2019structural,alain2016understanding}, and where text reads them with attention interventions~\citep{geva2023dissecting,neo2024towards,kaduri2024whats}.

\paragraph{Models.}
We study five native checkpoints: SAIL-7B, Gemma-4-12B, Mono-InternVL-2B, EVEv2-7B and Fuyu-8B~\citep{lei2025scalability,team2026gemma,luo2025monointernvl,diao2025evev2,fuyu-8b}.
For comparison, we include four NEO checkpoints (NEO1.0 and NEO1.5 at 2B and 9B), which encode the image in a \emph{pre-buffer}, a block placed before the pretrained language layers~\citep{diao2025pixels,diao2026pixels}.
Two encoder-based references, LLaVA-1.5-7B and Qwen2.5-VL-7B, use a separate vision encoder~\citep{liu2023improved,bai2025qwen25vl} (Appendix~\ref{app:probe-protocol}).

\begin{figure*}[t]
 \centering
 \begin{minipage}{0.9\linewidth}
 \includegraphics[width=\linewidth]{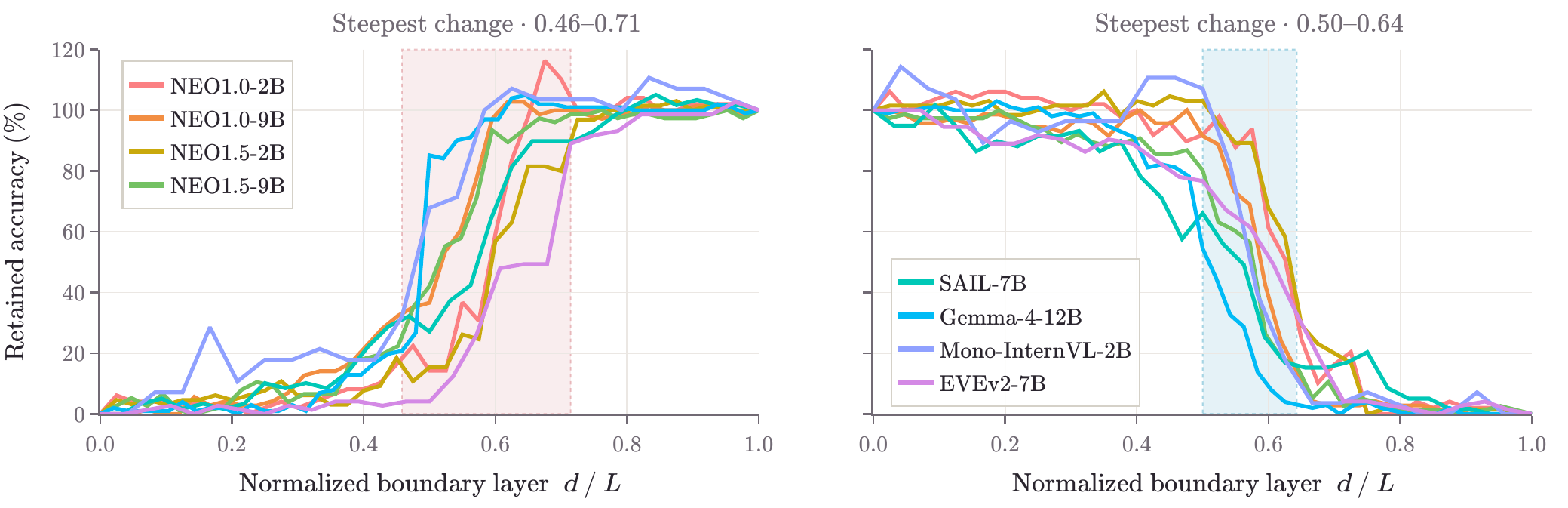}
 \par\nointerlineskip
 \noindent\makebox[\linewidth][l]{%
 \hspace*{0.059398\linewidth}%
 \begin{subfigure}[t]{0.422301\linewidth}
 \caption{Suffix cut}
 \end{subfigure}%
 \hspace{0.073444\linewidth}%
 \begin{subfigure}[t]{0.422301\linewidth}
 \caption{Prefix cut}
 \end{subfigure}%
 }
 \end{minipage}
 \captionsetup{skip=6pt}
 \caption{\textbf{Text tokens read the image in the middle layers.}
 Retained accuracy is MMVP strict-pair accuracy after a cut, relative to the intact model.
 (a) The suffix cut keeps text-to-image attention through layer $d$ and tests \emph{sufficiency}. (b) The prefix cut removes it before layer $d$ and tests \emph{necessity}.
 Shaded bands mark the steepest changes across models.}
 \label{fig:attention-boundary}
\end{figure*}

\subsection{The language model takes on the role of a vision encoder}
\label{subsec:exp1-probe}

We first ask where visual features form in a native VLM.
At each layer, we train an attentive probe to predict the ImageNet class~\citep{deng2009imagenet} from the hidden states at image-token positions, with the model frozen.
Probe accuracy measures how much information about the class these states carry~\citep{alain2016understanding,hewitt2019structural}.
Fig.~\ref{fig:layerwise-probe} plots top-1 accuracy against normalized depth $\ell/L$, where $L$ is the number of layers.

\paragraph{Explicit visual encoding in NEO.}
NEO places its pre-buffer before the pretrained language layers (Fig.~\ref{fig:architecture-overview}(b)) and fixes its depth in advance rather than learning it during training~\citep{diao2025pixels,diao2026pixels}.
Probe accuracy rises steeply inside the pre-buffer and changes little afterward (Fig.~\ref{fig:layerwise-probe}(a)).
NEO thus removes the separate encoder module but keeps an encoder-like division of computation inside the language model.

\paragraph{Implicit visual encoding in other native models.}
The other five native models have no block assigned to visual encoding (Fig.~\ref{fig:architecture-overview}(c)), and image and text tokens pass through the same layers.
Gemma-4-12B reaches $90\%$ of its peak probe accuracy by $\ell/L=0.15$.
The others build visual features more gradually, and all reach it by $\ell/L=0.61$ (Fig.~\ref{fig:layerwise-probe}(b)).
The visual features are largely formed by the middle layers.
In the encoder-based references, the image arrives already encoded, and probe accuracy is near its peak from the first layer.
Removing the vision encoder therefore does not remove visual encoding, which the language model now performs in its own layers.

\subsection{Text reads the image in the middle layers}
\label{subsec:exp2-boundary}

The probes show where visual features form, and we next ask where text reads them.
Attention knockout~\citep{geva2023dissecting,neo2024towards,kaduri2024whats} blocks text-to-image attention in a range of layers.
It leaves the computation at image tokens and text-to-text attention unchanged, so it tests whether the text predictions depend on access to the image in these layers.
We apply it to Multimodal Visual Patterns (MMVP)~\citep{tong2024eyes}, a benchmark of basic visual perception.
We exclude Fuyu-8B because its MMVP accuracy is too low (Appendix~\ref{app:masking-protocol}).
Let $\mathrm{Acc}(\mathcal{K})$ be the MMVP accuracy when text attends to the image only in the set $\mathcal{K}$ of layers. We report the \emph{retained accuracy}
\begin{equation}
\mathrm{RA}(\mathcal{K})=\mathrm{Acc}(\mathcal{K})\,/\,\mathrm{Acc}(\{1,\dots,L\}),
\label{eq:retained-accuracy}
\end{equation}
and move a boundary layer $d$ through the layers.
The \emph{suffix cut} (Fig.~\ref{fig:attention-boundary}(a)) keeps $\mathcal{K}=\{1,\dots,d\}$ and tests \emph{sufficiency}. If accuracy recovers by layer $d$, the model has read enough of the image by then.
The \emph{prefix cut} (Fig.~\ref{fig:attention-boundary}(b)) keeps $\mathcal{K}=\{d,\dots,L\}$ and tests \emph{necessity}. If accuracy collapses once $d$ passes a layer range, access to the image in later layers cannot make up for the removed reading (Appendix~\ref{app:masking-protocol}).

\paragraph{Reading is concentrated in the middle layers.}
Under the suffix cut, accuracy rises most sharply once the retained access to the image extends into the middle layers.
Under the prefix cut, it falls most sharply once the removed access reaches them (Fig.~\ref{fig:attention-boundary}).
Across the checkpoints, the steepest changes lie between $\ell/L=0.46$ and $0.71$.
Early access is not enough, and late access cannot replace the middle layers.

Does reading start as soon as the visual features are ready?
SAIL-7B, Mono-InternVL-2B and EVEv2-7B do not settle the question, since their text reads the image at or just after the depth where the features form (Appendix~\ref{app:depth-summary}).
NEO and Gemma-4-12B form their features much earlier, by $\ell/L=0.23$, yet their text still reads mainly at $0.48$ to $0.63$.
Early encoding therefore does not move reading earlier.

\begin{takeawaybox}{Takeaway 1. Early fusion does not mean early reading. Text reads the image mainly in the middle layers of the language model.}
This holds even in NEO and Gemma-4-12B, which encode the image much earlier.
\end{takeawaybox}

These public models, however, differ in data, scale and training recipe.
To find what causes the gap, we next build models that differ in one thing at a time.
\section{ Does a gap remain with the same weights and data? }
\label{sec:building}

We now build a native and an encoder-based model from the same components and ask whether a gap remains.
Both use one Qwen3-0.6B language model with 28 layers~\citep{yang2025qwen3} and one training recipe (Appendices~\ref{app:training-setup}--\ref{app:caption-eval}).
We first teach this language model to encode the image (Sec.~\ref{subsec:direct-ce}) and then use the same layers in both models (Sec.~\ref{subsec:placement}).

\subsection{Learning visual encoding inside the language model }
\label{subsec:direct-ce}
\label{subsec:feature-retention}

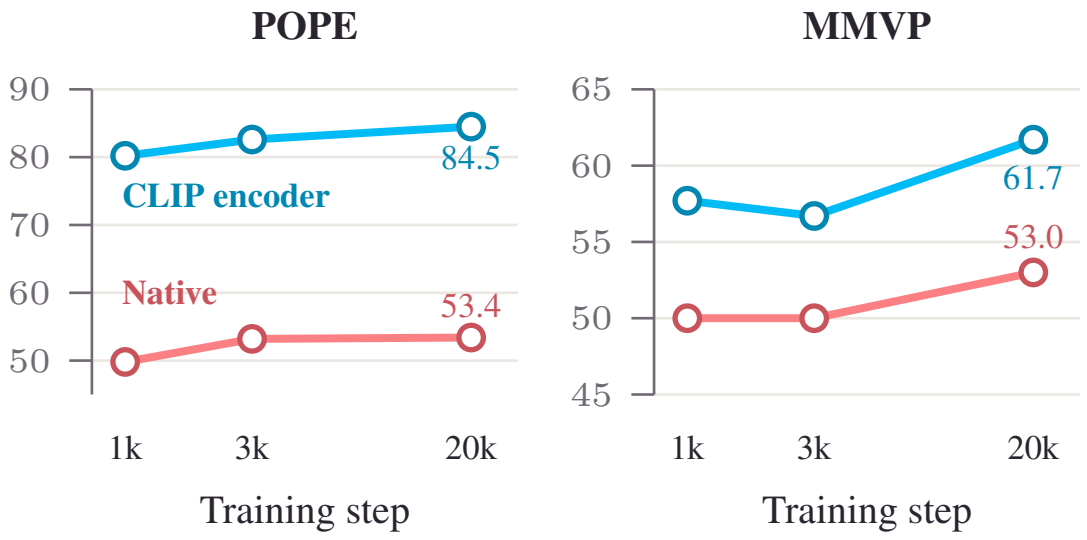
\begin{figure}[t]
\centering
\begin{tikzpicture}[
  nlab/.style={font=\figticks,text=nativedark,inner sep=1.5pt,align=left},
  tlab/.style={font=\figticks,text=externaldark,inner sep=1.5pt,align=left}]
\begin{groupplot}[paperplot,
  group style={group size=2 by 1, horizontal sep=9mm},
  width=44mm, height=36mm,
  xmode=log, xmin=750, xmax=30000,
  xtick={1000,3000,20000}, xticklabels={1k,3k,20k},
  xticklabel style={font=\figticks,text=tableink},
  xlabel={Training step}]
\nextgroupplot[title={\strut POPE}, ymin=45, ymax=90, ytick={50,60,70,80,90}]
\addplot[seriesline={plotexternal}{externaldark}] coordinates {(1000,80.2) (3000,82.6) (20000,84.5)};
\addplot[seriesline={plotnative}{nativedark}] coordinates {(1000,49.8) (3000,53.2) (20000,53.4)};
\node[tlab,anchor=north] at (axis cs:20000,83.0) {84.5};
\node[nlab,anchor=south] at (axis cs:20000,55.0) {53.4};
\node[tlab,anchor=north west] at (axis cs:900,77.5) {\textbf{CLIP encoder}};
\node[nlab,anchor=south west] at (axis cs:900,57) {\textbf{Native}};
\nextgroupplot[title={\strut MMVP}, ymin=45, ymax=65, ytick={45,50,55,60,65}]
\addplot[seriesline={plotexternal}{externaldark}] coordinates {(1000,57.7) (3000,56.7) (20000,61.7)};
\addplot[seriesline={plotnative}{nativedark}] coordinates {(1000,50.0) (3000,50.0) (20000,53.0)};
\node[tlab,anchor=north] at (axis cs:20000,60.6) {61.7};
\node[nlab,anchor=south] at (axis cs:20000,54.0) {53.0};
\end{groupplot}
\end{tikzpicture}
\caption{\textbf{Direct native training learns to encode slowly.}
A native model trained directly on image patches is compared with a model that uses a CLIP encoder.
Both use the same Qwen3-1.7B language model, data and schedule.}
\label{fig:direct-training}
\end{figure}

\paragraph{Direct native training.}
Trained directly on image patches, a native model learns to encode slowly. In a Qwen3-1.7B pilot, it shows no sign of catching up with a model with a CLIP encoder~\citep{radford2021clip} on POPE~\citep{li2023evaluating} or MMVP (Fig.~\ref{fig:direct-training}).
After 1k steps, the CLIP model is already ahead of the native model after 20k steps on both.
EVE reports similar difficulties~\citep{diao2024unveiling}.
We therefore first teach the language model to encode, instead of waiting for it to learn visual features from captions.
We supervise its image tokens with feature distillation~\citep{ranzinger2024amradio,shang2024theia,sariyildiz2024unic,miles2024understanding,ranzinger2024phis} and then train it on captions.

\paragraph{Learning visual features while preserving language ability.}
Unfreezing the whole language model during distillation gives the strongest visual features but severely degrades language ability (Appendix~\ref{app:language-preservation}), consistent with catastrophic forgetting~\citep{zhai2023investigating}.
We therefore freeze the language weights and add a \emph{visual branch} in every layer, used only by image tokens and initialized from them (Appendix~\ref{app:distillation-design}).
We distill this branch on ImageNet-1K so that the final-layer image tokens match a SigLIP2 NaFlex teacher~\citep{tschannen2025siglip}.
Image-specific attention projections (visual attention) work better as this branch than an image-specific feed-forward layer (visual FFN), on every measure and with fewer parameters (Tab.~\ref{tab:distill-main}).
With the visual-attention branch, the 28 layers of the language model act on image tokens as \emph{visual layers}.
A probe on their final-layer image tokens reaches $69.5\%$ ImageNet top-1, so the language model can learn to encode the image.

\begin{table}[!h]
\centering
\caption{\textbf{Distilling visual features into the language model.} We probe the final-layer image tokens with ImageNet top-1, ADE20K mIoU and COCO image-to-text R@1. Each branch is initialized from the language weights. The SigLIP2 teacher is evaluated with the same probes.}
\label{tab:distill-main}
\begin{papertable}
\footnotesize
\maintablerows
\setlength{\tabcolsep}{3.5pt}%
\begin{tabularx}{\linewidth}{@{}Yrrr@{}}
\toprule
\textbf{Setting} & \textbf{ImageNet} & \textbf{ADE20K} & \textbf{COCO} \\
\midrule
SigLIP2 teacher & 86.1 & 36.5 & 67.3 \\
\midrule
\tablegrouprow{groupa}{4}{Visual branch}
Visual attention (178M) & \textbf{69.5} & \textbf{27.8} & \textbf{43.2} \\
Visual FFN (266M) & 68.6 & 26.3 & 42.9 \\
\bottomrule
\end{tabularx}
\end{papertable}
\end{table}

\subsection{The same visual layers, inside or in front of the language model }
\label{subsec:placement}

\paragraph{Two models from the same components.}
The distilled visual layers can be used in two ways.
In the \emph{native model}, they stay inside the language model. Image and text tokens form one sequence, and image tokens use the visual branch in every layer.
Text attends to them, as in native designs with image-specific parameters~\citep{luo2025monointernvl,diao2025evev2}.
In the \emph{encoder-based model}, the same layers run on the image alone as a separate 28-layer encoder.
A two-layer MLP connector maps their output into the input space of the language model. In language processing, these image tokens then pass through the language model with the language weights, like the text tokens.
The encoder reuses the feed-forward weights of the language model, so the two models have almost the same number of parameters.
We train all weights of each model on about 1.3M image-caption pairs with long captions, using only the caption loss.
The pairs are drawn from a pool of 7.05M, and both models see them in the same order.
The encoder-based model passes image tokens through the visual layers and then through the language layers, doubling the computation spent on the image.
To test whether this extra computation helps without learned visual features, we also train both models without distillation.

\paragraph{Metrics.}
We evaluate on COCO validation images~\citep{lin2014microsoft} in two ways.
First, each model generates a caption, and CAPEval~\citep{liu2026capeval} scores it against a checklist of facts about the image.
\emph{Coverage} is the percentage of facts that the caption mentions, and \emph{precision} is the percentage of mentioned facts that are correct.
Second, \emph{caption perplexity} measures how well a model predicts a human-written reference caption of each image.
It is the exponential of the average negative log-likelihood per caption token, so lower is better.
It needs neither generation nor a judge, which makes it a fine-grained measure for comparing ablations.
Appendices~\ref{app:caption-eval} to~\ref{app:two-pass-details} give the definitions, all scores and the confidence intervals.

\begin{figure}[t]
\centering
\begin{tikzpicture}[
  nlab/.style={font=\figticks,text=nativedark,inner sep=1.5pt},
  tlab/.style={font=\figticks,text=externaldark,inner sep=1.5pt}]
\begin{groupplot}[paperplot,
  group style={group size=3 by 1, horizontal sep=9.5mm},
  width=33mm, height=31mm,
  enlarge x limits=false, xmin=-0.38, xmax=1.6, xtick={0,1},
  xticklabels={{none},{distilled}},
  xticklabel style={font=\figticks,text=tableink,text height=1.6ex,text depth=0.3ex}]
\nextgroupplot[title={\strut Coverage}, ymin=25, ymax=50, ytick={25,30,35,40,45,50}]
\addplot[seriesline={plotnative}{nativedark}] coordinates {(0,35.2) (1,41.2)};
\addplot[seriesline={plotexternal}{externaldark}] coordinates {(0,32.1) (1,45.2)};
\node[nlab,anchor=west,xshift=2pt] at (axis cs:1,41.2) {41.2};
\node[tlab,anchor=west,xshift=2pt] at (axis cs:1,45.2) {45.2};
\nextgroupplot[title={\strut Precision}, ymin=20, ymax=50, ytick={20,30,40,50},
  legend style={at={(0.5,1)},anchor=south,yshift=4.5mm,legend columns=2,draw=none,fill=none,font=\figticks,
    /tikz/every even column/.append style={column sep=4mm}}]
\addplot[seriesline={plotnative}{nativedark}] coordinates {(0,26.9) (1,40.3)};
\addplot[seriesline={plotexternal}{externaldark}] coordinates {(0,26.6) (1,47.2)};
\legend{Native,Encoder-based}
\node[nlab,anchor=west,xshift=2pt] at (axis cs:1,40.3) {40.3};
\node[tlab,anchor=west,xshift=2pt] at (axis cs:1,47.2) {47.2};
\nextgroupplot[title={\strut Perplexity}, ymin=60, ymax=135, ytick={60,80,100,120}]
\addplot[seriesline={plotnative}{nativedark}] coordinates {(0,125.6) (1,107.1)};
\addplot[seriesline={plotexternal}{externaldark}] coordinates {(0,129.0) (1,76.2)};
\node[nlab,anchor=west,xshift=2pt] at (axis cs:1,107.1) {107.1};
\node[tlab,anchor=west,xshift=2pt] at (axis cs:1,76.2) {76.2};
\end{groupplot}
\end{tikzpicture}
\caption{\textbf{The same visual layers work better as a separate encoder.}
The plot compares native and encoder-based models trained with and without distillation. With distillation, the encoder-based model is better on every measure.}
\label{fig:placement}
\label{tab:placement}
\end{figure}
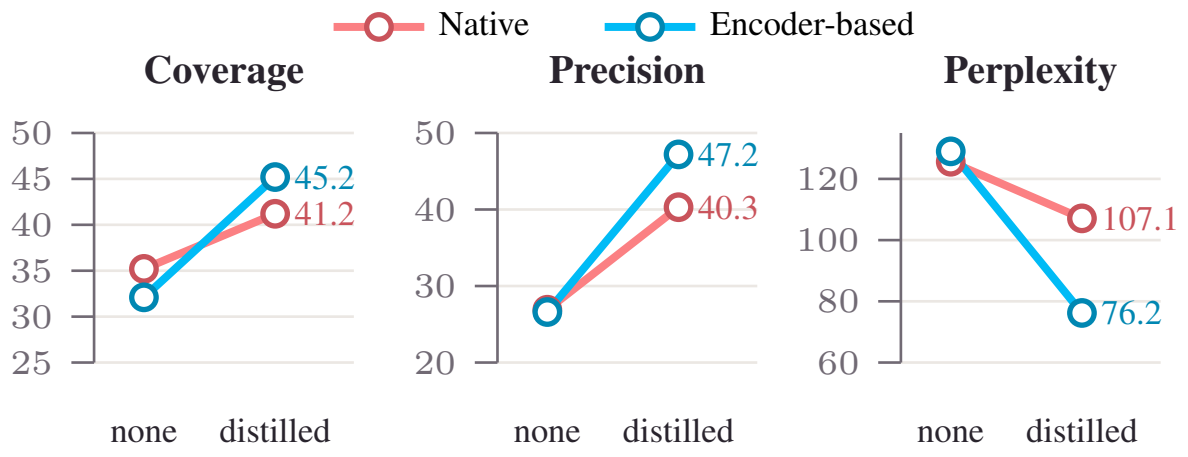
\begin{figure*}[t]
\centering
\begin{tikzpicture}[
  nlab/.style={font=\figticks,text=nativedark,inner sep=5pt},
  tlab/.style={font=\figticks,text=externaldark,inner sep=5pt},
  plab/.style={font=\figticks,text=plotpurpledark,inner sep=5pt},
  mlab/.style={font=\figticks,text=tablemuted,inner sep=5pt}]
\begin{groupplot}[paperplot,
  group style={group size=3 by 1, horizontal sep=8mm, y descriptions at=edge left},
  width=45mm, height=48mm,
  ymin=0.4, ymax=6.6, y dir=reverse,
  ytick={1,2,3,4,5,6},
  yticklabels={
    {Native},
    {\quad + additional output projection},
    {\quad + separate softmax over image keys},
    {\quad + same projections, joint softmax},
    {\quad + learned reading depth},
    {Encoder-based model}},
  yticklabel style={font=\figticks,text=tableink,align=left,anchor=east,text width=53mm},
  y axis line style={draw=none}, ytick style={draw=none},
  x axis line style={draw=tablemuted,line width=0.5pt}, xtick style={draw=tablemuted,line width=0.5pt}]
\nextgroupplot[title={\strut Coverage}, xmin=40, xmax=46.5, xtick={40,42,44,46}]
\draw[plotexternal,dashed,line width=0.8pt] (axis cs:45.2,0.4)--(axis cs:45.2,6.6);
\addplot[seriesdots=nativedark] coordinates {(41.2,1) (44.6,2) (42.8,3) (42.1,4) (40.6,5)};
\addplot[seriesdots=externaldark] coordinates {(45.2,6)};
\node[nlab,anchor=west] at (axis cs:41.2,1) {41.2};
\node[nlab,anchor=west] at (axis cs:42.8,3) {42.8};
\node[nlab,anchor=west] at (axis cs:42.1,4) {42.1};
\node[nlab,anchor=west] at (axis cs:40.6,5) {40.6};
\node[tlab,anchor=east] at (axis cs:45.2,6) {45.2};
\node[nlab,anchor=east] at (axis cs:44.6,2) {44.6};
\nextgroupplot[title={\strut Precision}, xmin=38, xmax=50.5, xtick={40,44,48}]
\draw[plotexternal,dashed,line width=0.8pt] (axis cs:47.2,0.4)--(axis cs:47.2,6.6);
\addplot[seriesdots=nativedark] coordinates {(40.3,1) (42.6,2) (44.7,3) (44.5,4) (40.5,5)};
\addplot[seriesdots=externaldark] coordinates {(47.2,6)};
\node[nlab,anchor=west] at (axis cs:40.3,1) {40.3};
\node[nlab,anchor=east] at (axis cs:44.7,3) {44.7};
\node[nlab,anchor=east] at (axis cs:44.5,4) {44.5};
\node[nlab,anchor=west] at (axis cs:40.5,5) {40.5};
\node[tlab,anchor=east] at (axis cs:47.2,6) {47.2};
\node[nlab,anchor=west] at (axis cs:42.6,2) {42.6};
\nextgroupplot[title={\strut Perplexity}, xmin=70, xmax=112, xtick={70,80,90,100,110}]
\draw[plotexternal,dashed,line width=0.8pt] (axis cs:76.2,0.4)--(axis cs:76.2,6.6);
\addplot[seriesdots=nativedark] coordinates {(107.1,1) (104.2,2) (98.9,3) (102.3,4) (105.4,5)};
\addplot[seriesdots=externaldark] coordinates {(76.2,6)};
\node[nlab,anchor=east] at (axis cs:107.1,1) {107.1};
\node[nlab,anchor=east] at (axis cs:104.2,2) {104.2};
\node[nlab,anchor=east] at (axis cs:98.9,3) {98.9};
\node[nlab,anchor=east] at (axis cs:102.3,4) {102.3};
\node[nlab,anchor=east] at (axis cs:105.4,5) {105.4};
\node[tlab,anchor=west] at (axis cs:76.2,6) {76.2};
\end{groupplot}
\end{tikzpicture}
\caption{\textbf{Changing how text reads the image does not close the gap.}
All models share the distilled visual layers; the dashed line marks the encoder-based model.
Indented rows vary reading (Sec.~\ref{sec:reading}), and none reaches it; learned reading depth uses paired offsets (Tab.~\ref{tab:ablation-capeval}).
}
\label{fig:models}
\label{tab:reading-variants}
\label{tab:two-pass}
\end{figure*}
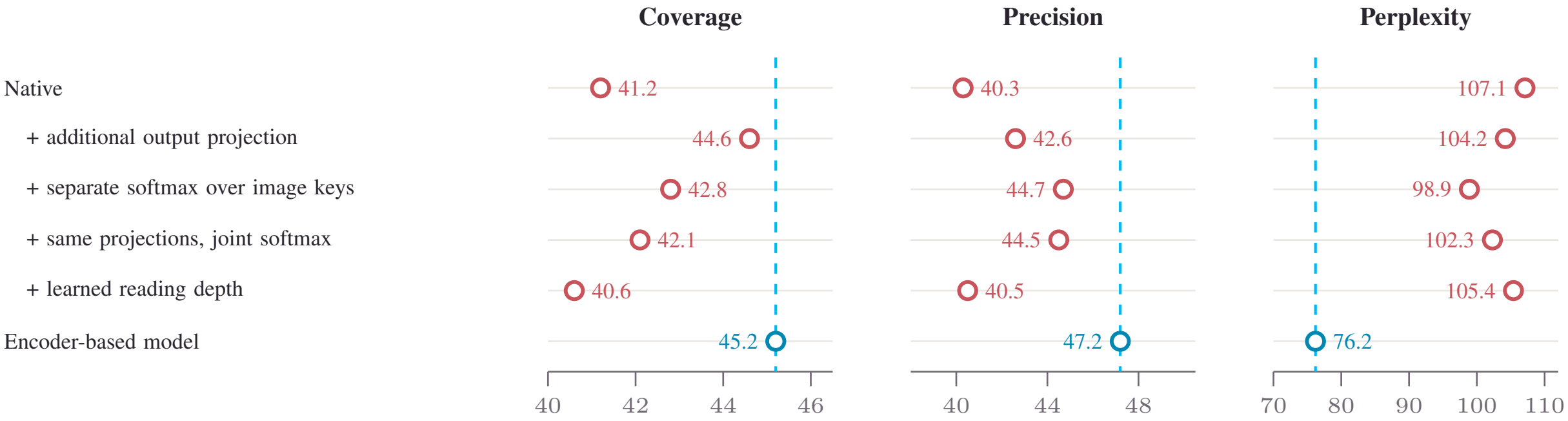

\paragraph{Results.}
With distillation, the encoder-based model is better on every measure (Fig.~\ref{fig:placement}).
Compared with the native model, it raises coverage from $41.2$ to $45.2$ and precision from $40.3$ to $47.2$, and lowers caption perplexity from $107.1$ to $76.2$.
The encoder-based model also scores higher on object presence in POPE~\citep{li2023evaluating} ($72.2$ vs.\ $70.3$ AUROC) and on compositional matching in SugarCrepe~\citep{hsieh2023sugarcrepe} ($75.2$ vs.\ $72.1$).
We score both benchmarks by the likelihood of each candidate statement given the image.
A 1.7B language model shows the same direction (Appendix~\ref{app:scores-of-record}).

Distillation also raises the precision of the native model, from $26.9$ to $40.3$, but it helps the encoder-based model more.
Without distillation, both models are poor and the encoder-based model is no better, so its extra computation cannot replace learned visual features (Sec.~\ref{subsec:two-pass} further tests extra encoding compute after distillation).

\begin{takeawaybox}{Takeaway 2. A native VLM can learn to encode images, but the same layers work better as a separate encoder in front of the language model.}
With the same visual layers, parameters and data, the encoder-based model describes images more completely and more accurately.
\end{takeawaybox}

Both models are built from the same visual layers, so the gap does not come from what these layers can encode.
Extra image computation alone does not explain it either.
It must come from how the native model uses these layers, and we first ask whether its text reads the image poorly.
\section{ Does text read the image poorly? }
\label{sec:reading}

Why do the same visual layers work better in front of the language model?
In native models, text reads the image mainly in the middle layers (Sec.~\ref{sec:understanding}).
At such a layer $\ell$, the image tokens of our native model have passed through only $\ell$ visual layers.
Those of the encoder-based model have passed through all 28 visual layers and $\ell$ language layers.
We first test whether the gap comes from how text reads the image, and then turn to the image it reads (Sec.~\ref{sec:handoff}).

If the gap to the encoder-based model comes from reading, a better reading mechanism should close it.
In every layer of the native model, each text token attends over all earlier tokens, image and text alike, within one softmax.
The attended image values then pass through the layer's output projection into the state of the text token.
Reading could fail in the features that text reads, in the attention that text gives them, or in the depth from which text reads them.
For each possible cause, we train a native model that targets it (Appendix~\ref{app:reader-variants}) and verify that the change has the intended effect.
If the cause explains the gap, this model should come close to the encoder-based model (Fig.~\ref{fig:models}).

\paragraph{Hypothesis 1: the features have degraded by the time they are read.}
Caption training updates the visual branch through the caption loss alone, and the distilled features drift.
On the final-layer image tokens, a nearest-class-mean probe over 100 ImageNet classes drops from $87.9\%$ for the distilled visual layers to $38.4\%$ after caption training (Appendix~\ref{app:caption-eval}).
The last layer of the separate encoder in the encoder-based model keeps $75.1\%$.
If text struggles because it reads these degraded features, keeping the features should close the gap.
We therefore keep the usual read and add a second one, in which text attends to the image keys alone.
This second read writes its result through an \emph{additional output projection}.
This variant keeps the features, with a final-layer probe accuracy of $72.3\%$.
Its coverage rises to $44.6$, close to the $45.2$ of the encoder-based model.
Its precision and caption perplexity stay far behind, at $42.6$ vs.\ $47.2$ and $104.2$ vs.\ $76.2$.
Keeping the features thus helps coverage. Degraded features, however, are not the main cause of the gap.

\paragraph{Hypothesis 2: text keys take attention away from image keys.}
Image and text keys compete in one softmax, so the attention weights on the image and on the text sum to one.
Every generated word adds a text key, so the image may receive less and less attention as the caption grows.
Image keys may also score lower overall, because the visual branch computes them with its own projections.
We therefore give the image keys a \emph{separate softmax} and write the image read through its own output projection.
The image weights then sum to one, however many text keys there are and however low image keys score overall.
The image's contribution then shrinks only $1.5$-fold over a long caption, against $7.9$-fold in the native model.
Caption perplexity falls to $98.9$, the lowest of any change to reading.
A control that adds the projection but keeps the joint softmax reaches $102.3$.
The separate softmax thus helps beyond the projection alone.

\paragraph{Hypothesis 3: text reads features that are not yet encoded.}
Because image tokens are encoded in the same pass as the text, a text token in layer $\ell$ attends to image tokens that have passed through only $\ell$ layers.
In the lower layers, these tokens are far from their final features.
With a \emph{learned reading depth}, every text layer instead learns which depth of image tokens to read, as a weighting over all depths.
Text layers 4 to 16 learn to read mainly from depths 14 to 24 (Appendix~\ref{app:reader-variants}).
Nevertheless, caption perplexity only falls to $105.4$.
Coverage and precision barely change.
Reading better-encoded image tokens is thus not enough.

\begin{figure*}[t]
\centering
\includegraphics[width=0.948\linewidth]{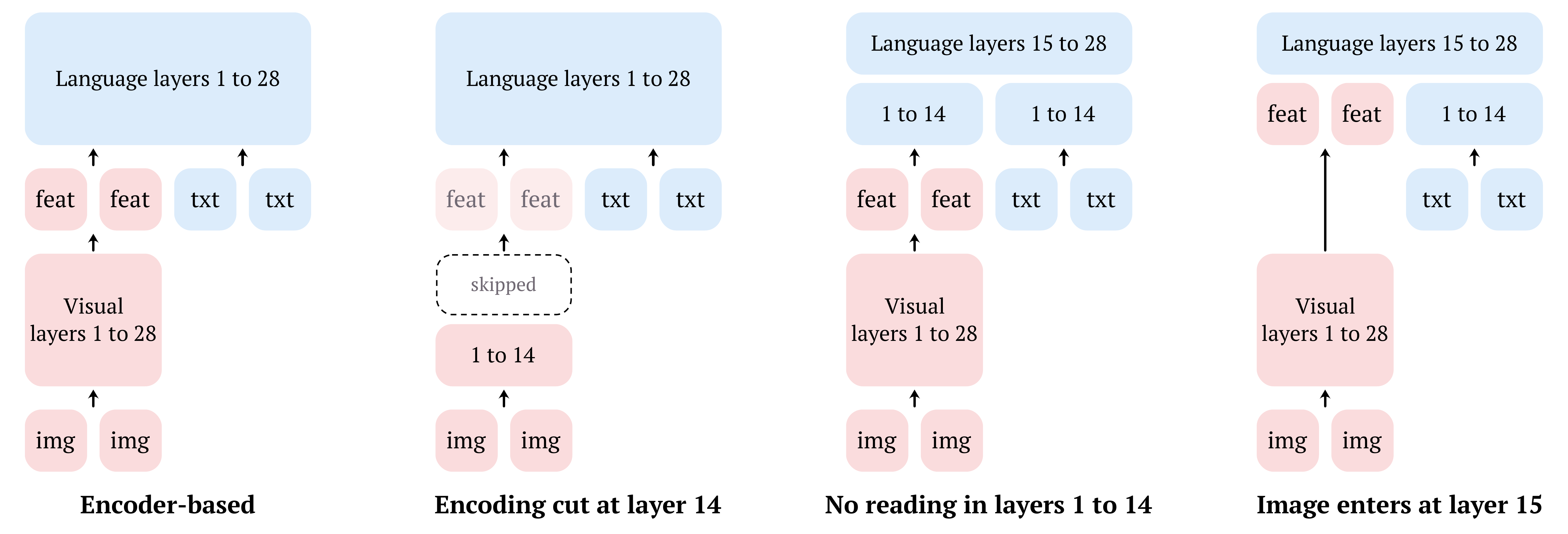}
\caption{\textbf{The encoder-based model and the tests that shorten its encoding, language processing or reading.}
Blocks are groups of layers, read from bottom to top. Pink blocks are visual layers, and blue blocks are language layers.
A block spanning image and text tokens lets text attend to the image.
The tests run on the shared-weight encoder-based model (Sec.~\ref{subsec:two-pass}).}
\label{fig:anatomy}
\label{fig:handoff}
\end{figure*}

\paragraph{No change to reading is sufficient.}
Each variant does what it was designed to do, yet none reaches the encoder-based model.
Even the separate softmax, the strongest variant, trails the encoder-based model in caption perplexity ($98.9$ vs.\ $76.2$) and precision ($44.7$ vs.\ $47.2$).
Even added up, the three perplexity gains close only $12.8$ of $30.9$ points.

\begin{takeawaybox}{Takeaway 3. Changing how text attends to the image does not close the gap.}
This holds for the features that text reads, the attention it gives them and the depth from which it reads them.
\end{takeawaybox}

None of these variants adds language processing.
\section{Does the native model run out of depth?}
\label{sec:handoff}

Text uses the image through three steps.
In \emph{encoding}, visual layers turn patches into visual features.
In \emph{language processing}, the encoded image passes through language layers with the language attention projections.
In \emph{reading}, text attends to the image in these same layers.
Each step needs many layers, and in a native model all three share one stack.

\subsection{What the encoder-based model does differently}
\label{subsec:handoff-observation}

The encoder-based model encodes the image with all 28 visual layers before the language model sees it.
The connector then places the result at the input of the language model.
These tokens pass through all 28 language layers with the language weights, while text reads them (Fig.~\ref{fig:anatomy}).
In contrast, the visual branch of the native model computes the image tokens in parallel with the text.
The native model therefore differs in two ways.
(i) Text in layer $\ell$ reads image tokens that are encoded only up to layer $\ell$, not a finished encoding.
(ii) The image tokens receive no language processing.
In our native model, a layer that encodes the image cannot also give it language processing.
We first remove one difference at a time and then shorten each step.

\subsection{Removing only one difference is not enough}
\label{subsec:two-pass}

\begin{table}[t]
\centering
\caption{\textbf{Shortening encoding, language processing or reading raises caption perplexity.} Each model is compared with the reference above it. PPL is caption perplexity, and the $\Delta$ columns are changes in perplexity, CAPEval coverage and precision (Appendix~\ref{app:two-pass-details}).}
\label{tab:tests}
\begin{papertable}
\footnotesize
\maintablerows
\setlength{\tabcolsep}{3.5pt}%
\begin{tabularx}{\linewidth}{@{}Yrrrr@{}}
\toprule
\textbf{Model} & \textbf{PPL}\,$\downarrow$ & \textbf{$\Delta$PPL} & \textbf{$\Delta$Cov.} & \textbf{$\Delta$Prec.} \\
\midrule
\tablegrouprow{groupa}{5}{Against the encoder-based model}
Encoder-based, shared weights & 77.7 & $+1.5$ & $-0.8$ & $+1.7$ \\
\midrule
\tablegrouprow{groupa}{5}{Against the encoder-based model with shared weights}
No reading in layers 1 to 14 & 89.5 & $+11.8$ & $+0.7$ & $-2.4$ \\
Image enters at layer 15 & 100.5 & $+22.8$ & $-0.1$ & $-3.3$ \\
\midrule
\tablegrouprow{groupb}{5}{Against the native model}
Native, switch at layer 15 & 114.5 & $+7.4$ & $-1.3$ & $-3.4$ \\
\bottomrule
\end{tabularx}
\end{papertable}
\end{table}

The encoder-based model gives the image a finished encoding and language processing.
Each of the following native models gets only one of these.
The learned reading depth of Sec.~\ref{sec:reading} lets text read better-encoded image tokens.
These tokens still receive no language processing.
Perplexity falls only from $107.1$ to $105.4$.
Switching image tokens to the language attention projections at layer 15 gives them language processing, but cuts our final-layer-distilled branch to 14 layers, raising perplexity to $114.5$ (Tab.~\ref{tab:tests}).
Only the encoder-based model, which does both, reaches $76.2$.

\paragraph{A shared-weight encoder-based model for the tests.}
\label{subsec:handoff-controls}
To shorten each step separately, we build the encoder-based model from the native model itself.
The native model first runs on the image alone, and its final-layer image tokens then enter the same model together with the text.
This \emph{shared-weight encoder-based model} differs from the encoder-based model only in its norms, its connector and a readout layer, and it performs on par with it (Tab.~\ref{tab:tests}; Appendix~\ref{app:two-pass-details} calls it the two-pass model).
Encoding the image three times gives $77.8$ vs.\ $77.7$, so extra compute adds nothing once encoding finishes.

\subsection{Shortening any step hurts}
\label{subsec:shortening}

We now shorten each step of the shared-weight encoder-based model in turn (Fig.~\ref{fig:anatomy}).

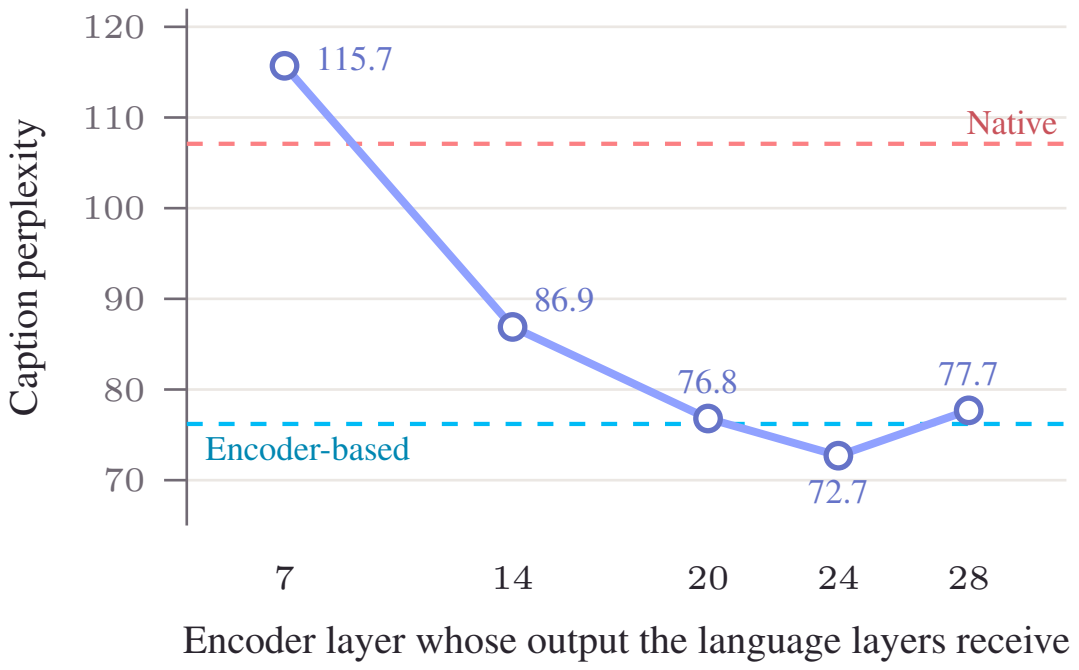
\begin{figure}[t]
\centering
\begin{tikzpicture}[
  plab/.style={font=\figticks,text=plotpurpledark,inner sep=2pt,align=left},
  nlab/.style={font=\figticks,text=nativedark,inner sep=1.5pt},
  tlab/.style={font=\figticks,text=externaldark,inner sep=1.5pt}]
\begin{groupplot}[paperplot,
  group style={group size=1 by 1},
  height=50mm,
  ymin=65, ymax=122, ytick={70,80,90,100,110,120},
  ylabel={Caption perplexity},
  xticklabel style={font=\figticks,text=tableink}]
\nextgroupplot[width=74mm, xmin=4, xmax=31, xtick={7,14,20,24,28},
  xlabel={Encoder layer whose output the language layers receive}]
\draw[plotnative,dashed,line width=0.8pt] (axis cs:4,107.1)--(axis cs:31,107.1);
\draw[plotexternal,dashed,line width=0.8pt] (axis cs:4,76.2)--(axis cs:31,76.2);
\node[nlab,anchor=south east] at (axis cs:31,107.1) {Native};
\node[tlab,anchor=north west] at (axis cs:4.3,75.8) {Encoder-based};
\addplot[seriesline={plotpurple}{plotpurpledark}] coordinates {(7,115.7) (14,86.9) (20,76.8) (24,72.7) (28,77.7)};
\node[plab,anchor=west] at (axis cs:7.6,116.5) {115.7};
\node[plab,anchor=south west] at (axis cs:14.3,87.3) {86.9};
\node[plab,anchor=south] at (axis cs:20,78.3) {76.8};
\node[plab,anchor=north] at (axis cs:24,71.3) {72.7};
\node[plab,anchor=south] at (axis cs:28,79.2) {77.7};
\end{groupplot}
\end{tikzpicture}
\caption{\textbf{The language layers need an image encoded by about 20 layers.}
The plot shows the caption perplexity of the shared-weight encoder-based model when its language layers receive the image from an earlier encoder layer.
A linear map takes these tokens to the space of the last layer. Dashed lines mark the native and the encoder-based model.
From layer 20 on, perplexity is at the level of the final layer.}
\label{fig:depth}
\end{figure}

\paragraph{Encoding needs most of the visual layers.}
\label{subsec:encoding-depth}
We first give the language layers the image tokens of an earlier encoder layer $d$ instead of the final layer, without retraining (Fig.~\ref{fig:depth}).
A ridge regression maps these tokens to the space of the final-layer tokens (Appendix~\ref{app:two-pass-details}).
With the image tokens of layer 7, caption perplexity is $115.7$, worse than the native model.
With those of layer 14, it is $86.9$, worse than with the final layer.
From layer 20 on, it reaches the level of the full model.
An image encoded by half of the visual layers is therefore not enough.
The last few layers are not needed, and layer 24 even beats the final layer.
These depths hold for our visual layers, which are distilled toward their final layer.

\paragraph{Language processing and reading also need many layers.}
\label{subsec:handoff-components}
We next shorten reading alone, and then language processing as well (Tab.~\ref{tab:tests}).
With \emph{no reading in layers 1 to 14}, the image still passes through these layers, but text cannot attend to it there.
Caption perplexity rises from $77.7$ to $89.5$, so reading only in the upper layers is not enough.
When the \emph{image enters at layer 15}, it also skips language processing there, and perplexity rises to $100.5$, close to the native model.
Text reads the image in the same layers in both models, so this further rise comes from the missing language processing.

\subsection{Why sharing one stack creates a depth conflict}
\label{subsec:depth-conflict}

Language processing and reading build on the encoded image, and each step needs many layers.
In one stack, the later encoding finishes, the fewer layers remain for the other two.
Our native model encodes in every layer, so its image gets no language processing, however its text reads it (Sec.~\ref{sec:reading}).
Switching halfway leaves layers for language processing, but cuts encoding short (Sec.~\ref{subsec:two-pass}).
Finishing encoding early eases the conflict.
Vision-only parameters match a separate encoder when placed in the earliest layers but not when spread over all of them~\citep{brown2026unbundling} (Appendix~\ref{app:concurrent}).

\paragraph{Relation to the public models.}
This also fits where public native VLMs read (Sec.~\ref{sec:understanding}).
In SAIL-7B, Mono-InternVL-2B and EVEv2-7B, features form only by the middle layers, and text starts reading once they do.
In NEO and Gemma-4-12B, features form early, yet text still reads mainly in the middle layers on MMVP.
The layers between encoding and reading still serve language processing, which helps our model even when text does not read there ($89.5$ vs.\ $100.5$, Tab.~\ref{tab:tests}).

\begin{takeawaybox}{Takeaway 4. Encoding competes with language processing and reading for depth.}
Each of the three steps takes many layers.
The later a native VLM finishes encoding, the fewer layers remain for language processing and reading.
\end{takeawaybox}
\section{Conclusion}
\label{sec:conclusion}
\label{sec:discussion}

A native VLM removes the vision encoder as a module, but its language model still does the encoder's work.
In public native VLMs, text reads the image mainly in the middle layers despite early fusion from layer 1.
In our controlled models, neither weaker visual features nor how text attends to the image is the main cause of the gap.
Our results point to depth instead, because encoding, language processing and reading each need many layers.
In our models, halving any of them hurts.
When a native VLM spreads encoding across the same stack, too few layers remain for the other two steps.
Removing the encoder thus removes its parameters, not the depth encoding needs.
Future native VLMs should budget depth for all three, for instance with pre-buffer layers that encode the image before the language layers~\citep{diao2025pixels}, or with visual layers that finish encoding early~\citep{brown2026unbundling}.
A natural next step is to test these designs in larger, instruction-tuned models and with other visual objectives.
\section*{LLM Usage Statement}
We used Claude to help edit the text and write training and evaluation code.
In the research, GPT-5.6 rewrites the training captions, and GPT-5.4 (\texttt{gpt-5.4-2026-03-05}) judges the CAPEval evaluation (Appendix~\ref{app:caption-eval}).
\clearpage
{
    \small
    \bibliographystyle{ieeenat_fullname}
    \begingroup\makeatletter

\endgroup
}

\clearpage
\onecolumn
\appendix
\section{Layer-wise probes}
\label{app:probe-protocol}

This appendix describes the attentive probes behind Fig.~\ref{fig:layerwise-probe}, which evaluate visual representations at every layer of the language model through ImageNet classification. Appendix~\ref{app:masking-protocol} gives the attention cuts of Fig.~\ref{fig:attention-boundary}.

\subsection{Models and layer indexing}
\label{app:probe-model-inventory}

Tab.~\ref{tab:probe-models} lists five native checkpoints, four NEO checkpoints with a pre-buffer, and two encoder-based references used in the layer-wise comparison. The native and NEO checkpoints pass raw image patches through their language models. LLaVA-1.5 and Qwen2.5-VL first process the image with an external vision encoder and pass its features to the language model. We extract states from the language model in both groups. The attention-cut study uses four native checkpoints and all four NEO comparisons, excluding Fuyu.

\begin{table}[htbp]
\centering
\caption{\textbf{Models and probe dimensions.} $L$ counts the blocks of the language model included in the layer-wise analysis, including NEO's pre-buffer. $D$ is the width of the extracted states, and $H=D/64$ is the number of heads in the attentive probe, not the VLM's attention head count. Rows below the rule are encoder-based references.}
\label{tab:probe-models}
\begin{papertable}
\begin{tabularx}{\linewidth}{Yrrr}
\toprule
\textbf{Checkpoint} & $L$ & $D$ & $H$ \\
\midrule
\texttt{Paranioar/NEO1\_0-2B-SFT} & 40 & 2048 & 32 \\
\texttt{Paranioar/NEO1\_0-9B-SFT} & 42 & 4096 & 64 \\
\texttt{Paranioar/NEO1\_5-2B-SFT} & 40 & 2048 & 32 \\
\texttt{Paranioar/NEO1\_5-9B-SFT} & 42 & 4096 & 64 \\
\texttt{ByteDance-Seed/SAIL-7B} & 32 & 4096 & 64 \\
\texttt{google/gemma-4-12B-it} & 48 & 3840 & 60 \\
\texttt{OpenGVLab/Mono-InternVL-2B} & 24 & 2048 & 32 \\
\texttt{BAAI/EVE-7B-HD-v2.0} & 28 & 3584 & 56 \\
\texttt{adept/fuyu-8b} & 36 & 4096 & 64 \\
\midrule
\texttt{llava-hf/llava-1.5-7b-hf} & 32 & 4096 & 64 \\
\texttt{Qwen/Qwen2.5-VL-7B-Instruct} & 28 & 3584 & 56 \\
\bottomrule
\end{tabularx}
\end{papertable}
\end{table}

Layer $\ell$ denotes the output of block $\ell$ of the language model, with $\ell=1,\ldots,L$. We plot normalized depth $\ell/L$, so the first point is the output of the first block rather than the input embedding. In NEO, the pre-buffer occupies the first 12 blocks of the 2B checkpoints and the first 6 blocks of the 9B checkpoints. These blocks are included in $L$, placing the pre-buffer boundaries at $12/40$ and $6/42$, respectively.

\subsection{Image preparation and feature extraction}
\label{app:probe-inputs}

The probes use the ImageNet-1K training split of 1,281,167 images and the validation split of 50,000 images~\citep{deng2009imagenet}. Training images receive a bicubic random resized crop to $224\times224$, with crop scale in $[0.08,1.0]$ and aspect ratio in $[3/4,4/3]$, followed by a horizontal flip with probability $0.5$. Validation images are resized to a shorter side of 256 pixels and center-cropped to $224\times224$. Each checkpoint's image processor is applied after these transformations, so the final token sequence follows that model's input pipeline.

Each input places the image in the checkpoint's multimodal template with its attention mask; no question prompt is added. At each block, we select the valid image-token rows, excluding text and padding positions from the probe. For an image with $T$ valid image tokens, let $X_\ell\in\mathbb{R}^{T\times D}$ denote these post-block states. We apply the checkpoint's final decoder normalization to obtain
\begin{equation}
\widetilde X_\ell=\operatorname{Norm}_{\mathrm{final}}(X_\ell).
\end{equation}
The same frozen normalization is used at every depth. The VLM parameters remain fixed throughout feature extraction and probe training.

\subsection{Attentive pooling and probe training}
\label{app:attentive-probe-details}

Each layer has its own attentive pooling classifier. We first apply non-affine batch normalization to valid image-token rows, with numerical constant $\epsilon=10^{-6}$. A learned query then pools the normalized states using bias-free key and value projections,
\begin{equation}
\bar X_\ell=\operatorname{BN}(\widetilde X_\ell),
\qquad K_\ell=\bar X_\ell W_\ell^K,
\qquad V_\ell=\bar X_\ell W_\ell^V,
\end{equation}
where $W_\ell^K,W_\ell^V\in\mathbb{R}^{D\times D}$. The query $q_\ell\in\mathbb{R}^D$ is initialized from $\mathcal{N}(0,0.02^2)$. We split the query, keys and values into $H=D/64$ heads. For head $h$, the pooled vector is
\begin{equation}
\alpha_{\ell,h}
=\operatorname{softmax}\left(\frac{q_{\ell,h}K_{\ell,h}^{\top}}{\sqrt{64}}\right),
\qquad z_{\ell,h}=\alpha_{\ell,h}V_{\ell,h}.
\end{equation}
The softmax ranges over valid image tokens. We concatenate the head outputs into $z_\ell\in\mathbb{R}^D$ and apply a bias-free linear classifier $W_\ell^C\in\mathbb{R}^{1000\times D}$ to predict the ImageNet class. The query, key and value projections, and classifier are trained separately for each layer. Probe width follows the width of the language model listed in Tab.~\ref{tab:probe-models}.

We train for one epoch using AdamW~\citep{loshchilov2017decoupled}, learning rate $10^{-3}$, weight decay $0.01$, and a global batch size of 4,096 across eight GPUs. The run contains 313 optimizer steps, with cosine learning-rate decay~\citep{loshchilov2016sgdr} to zero and no warmup. For an image with label $y$, each layer contributes a cross-entropy loss,
\begin{equation}
\mathcal{L}_\ell=-\log\left[\operatorname{softmax}(W_\ell^C z_\ell)\right]_y,
\qquad \mathcal{L}_{\mathrm{probe}}=\sum_{\ell=1}^L\mathcal{L}_\ell.
\end{equation}
The probes have disjoint parameters, so summing the losses gives each probe its own layer's gradient without averaging it over the number of layers. We report top-1 accuracy on the full validation split after this training budget.

\paragraph{Depth summaries.}
Let $a_\ell$ be a model's validation accuracy at layer $\ell$, and let $a_{\max}=\max_\ell a_\ell$. The dots in Fig.~\ref{fig:layerwise-probe}(b) mark
\begin{equation}
\ell_{90}=\min\{\ell\mid a_\ell\geq0.9a_{\max}\}.
\end{equation}
We report this first crossing as $\ell_{90}/L$, relative to each model's peak rather than an absolute $90\%$ accuracy. It marks when the probe reaches near-peak accuracy.

\section{Attention-cut definitions}
\label{app:masking-protocol}

\paragraph{Model coverage.}
We include Fuyu-8B in the ImageNet probe study but exclude it from the attention-cut analysis because its intact MMVP accuracy is too low to support an informative comparison. This floor effect limits the measurable degradation under attention removal and makes retained-accuracy ratios sensitive to small changes in correct-pair counts.

\begin{figure}[htbp]
 \centering
 \begin{subfigure}[t]{0.3\linewidth}
 \centering
 \includegraphics[width=\linewidth]{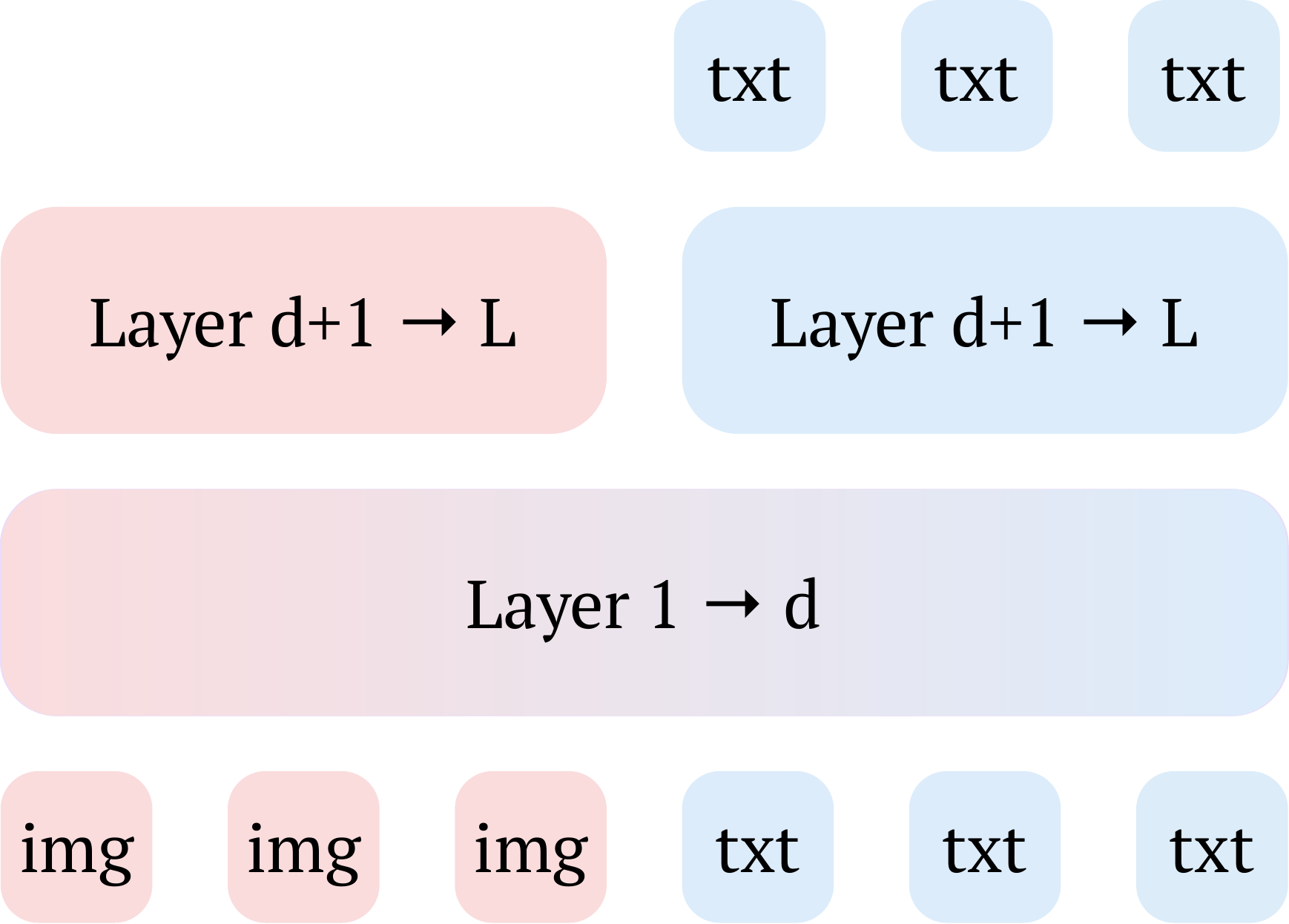}
 \caption{Suffix cut}
 \end{subfigure}\hspace{0.1\linewidth}
 \begin{subfigure}[t]{0.3\linewidth}
 \centering
 \includegraphics[width=\linewidth]{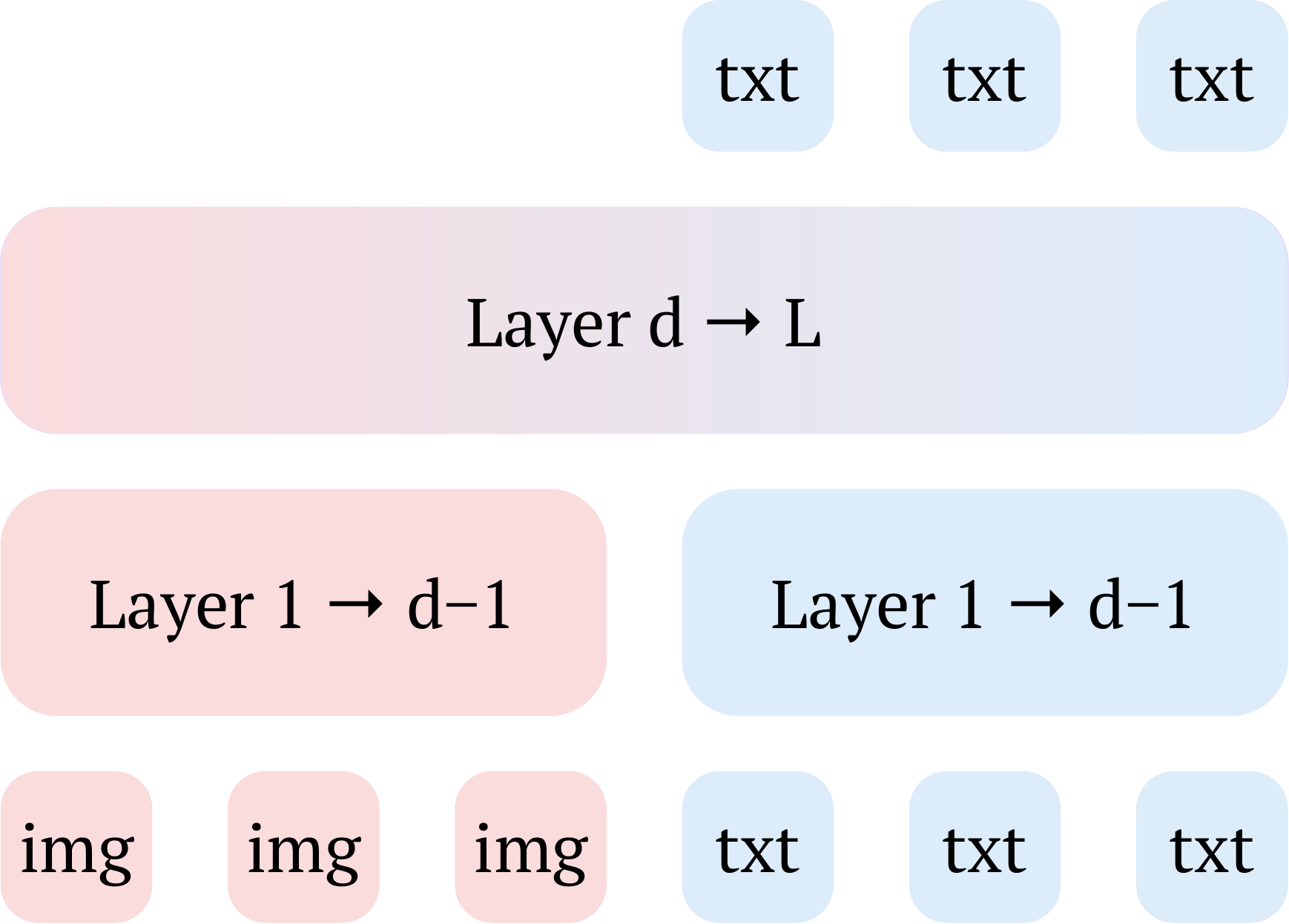}
 \caption{Prefix cut}
 \end{subfigure}
 \caption{\textbf{The two attention cuts of Fig.~\ref{fig:attention-boundary}.} Blocks are groups of layers, read from bottom to top; pink marks image tokens and blue marks text tokens. A block spanning image and text tokens lets text attend to the image, and separate blocks block this attention. (a) The suffix cut keeps text-to-image attention only in the lower layers, up to the boundary layer $d$. (b) The prefix cut keeps it only in the upper layers, from the boundary on. All other attention is unchanged. Layer ranges are schematic; Appendix~\ref{app:masking-protocol} gives the exact masks.}
 \label{fig:cut-schematic}
\end{figure}

Let $S_{ij}^{\ell}$ be the attention logit from query $i$ to key $j$, and $B_{ij}^{\ell}$ the model's original attention mask. We add an intervention mask $C_{ij}^{\ell,d}$:
\begin{equation}
a_{ij}^{\ell}=\mathrm{Softmax}_j(S_{ij}^{\ell}+B_{ij}^{\ell}+C_{ij}^{\ell,d}).
\end{equation}
For text queries and image keys, the suffix cut (Fig.~\ref{fig:cut-schematic}(a)) sets $C_{ij}^{\ell,d}=-\infty$ when $\ell>d$.
The prefix cut (Fig.~\ref{fig:cut-schematic}(b)) sets it to $-\infty$ when $\ell<d$. All other entries of $C$ are zero. Thus, the boundary layer is included in both cuts, and the original causal or modality-specific mask is preserved.

MMVP strict-pair accuracy requires both questions in each image pair to be answered correctly. Retained accuracy divides each intervention result by the intact model's accuracy. For Fig.~\ref{fig:attention-boundary}, we compute centered finite-difference slopes at sampled boundaries. We select the largest positive slope for the suffix cut and the largest-magnitude negative slope for the prefix cut. The shaded bands span these transition locations across architectures.

\paragraph{Interpreting the cuts.}
Each cut removes a cumulative range of text-to-image attention connections. We compare the first $90\%$ probe crossing with the steepest accuracy changes under these cuts to describe the progression from feature formation to cross-modal interaction. The cuts apply to all text queries, covering both direct image-to-answer attention and transfer through prompt tokens. These paths can substitute for one another under attention removal~\citep{salazar2026pathways}.

\paragraph{Chance level.}
Each MMVP question has two options, so random guessing gives a strict pair accuracy of $25\%$. With all text-to-image attention removed, every model scores $0\%$, consistent with giving the same answer to both questions of each pair.
\subsection{Encoding and reading depths per model}
\label{app:depth-summary}

Tab.~\ref{tab:depth-summary} lists the encoding and reading depths of each checkpoint. Encoding is the depth at which the probe first reaches $90\%$ of its peak accuracy. Reading is the depth of the steepest accuracy change under each cut, computed as described above. Fuyu-8B has no attention cuts. In every model, the steepest changes lie between $\ell/L=0.46$ and $0.71$, while the probe crossing ranges from $0.12$ to $0.61$. Keeping text-to-image attention only in the first $40\%$ of layers retains a median of $15\%$ of intact accuracy, while removing it from those same layers retains $96\%$. These medians use, for each model, the sampled boundary nearest to $d/L=0.4$, which lies between $0.39$ and $0.42$.

\begin{table}[htbp]
\centering
\caption{\textbf{Encoding and reading depths.} Encoding is the first normalized depth at which the probe reaches $90\%$ of its peak accuracy. Suffix and prefix give the depth of the steepest change in retained MMVP accuracy under each cut. Intact pairs counts the MMVP pairs answered correctly without intervention, out of 150. Fuyu-8B has no attention cuts.}
\label{tab:depth-summary}
\begin{papertable}
\begin{tabularx}{\linewidth}{Yrrrrrr}
\toprule
 & & & \textbf{Encoding} & \multicolumn{2}{c}{\textbf{Reading}} & \\
\cmidrule(lr){4-4}\cmidrule(lr){5-6}
\textbf{Checkpoint} & $L$ & \textbf{Pre-buffer end} & \subhead{probe $90\%$} & \subhead{suffix cut} & \subhead{prefix cut} & \textbf{Intact pairs} \\
\midrule
NEO1.0-2B & 40 & 0.30 & 0.23 & 0.60 & 0.60 & 49 \\
NEO1.0-9B & 42 & 0.14 & 0.12 & 0.57 & 0.60 & 71 \\
NEO1.5-2B & 40 & 0.30 & 0.23 & 0.60 & 0.63 & 65 \\
NEO1.5-9B & 42 & 0.14 & 0.12 & 0.57 & 0.60 & 76 \\
\midrule
SAIL-7B & 32 & -- & 0.53 & 0.59 & 0.59 & 59 \\
Gemma-4-12B & 48 & -- & 0.15 & 0.48 & 0.50 & 101 \\
Mono-InternVL-2B & 24 & -- & 0.46 & 0.46 & 0.54 & 28 \\
EVEv2-7B & 28 & -- & 0.61 & 0.71 & 0.64 & 73 \\
Fuyu-8B & 36 & -- & 0.50 & -- & -- & -- \\
\bottomrule
\end{tabularx}
\end{papertable}
\end{table}

\section{Direct native training pilot}
\label{subsec:direct-dilemma}
\label{app:direct-training}

This pilot supports Sec.~\ref{sec:building}. The native model and an encoder-based model using CLIP~\citep{radford2021clip} share the Qwen3-1.7B language model, training data and task-supervised schedule; only their image pathways differ. Both are trained on the same mixture of data from FineVision~\citep{wiedmann2025finevision} and LLaVA-OneVision-1.5~\citep{an2025llavaonevision15}. Tab.~\ref{tab:direct-pilot} reports POPE~\citep{li2023evaluating} and per-item MMVP scores~\citep{tong2024eyes}. The CLIP model at 1k steps is ahead of the native model at 20k steps on both. The pilot uses Qwen3-1.7B, and the controlled experiments of the main text use Qwen3-0.6B.

\begin{table}[ht]
\centering
\caption{\textbf{Direct native training in the Qwen3-1.7B pilot.} POPE and MMVP are scores on a 0--100 scale. MMVP is per-item, unlike the strict-pair metric in Sec.~\ref{sec:understanding}.}
\label{tab:direct-pilot}
\begin{papertable}
\setlength{\tabcolsep}{4pt}
\begin{tabularx}{\linewidth}{lYrr}
\toprule
\textbf{Step} & \textbf{Pathway} & \textbf{POPE} & \textbf{MMVP} \\
\midrule
1k & Encoder-based (CLIP) & 80.2 & 57.7 \\
1k & Native & 49.8 & 50.0 \\
\midrule
3k & Encoder-based (CLIP) & 82.6 & 56.7 \\
3k & Native & 53.2 & 50.0 \\
\midrule
20k & Encoder-based (CLIP) & 84.5 & 61.7 \\
20k & Native & 53.4 & 53.0 \\
\bottomrule
\end{tabularx}
\end{papertable}
\end{table}

\section{Distillation design}
\label{app:distillation-design}
\label{subsec:architecture-space}
\label{app:training-setup}

\begin{figure}[htbp]
 \centering
 \begin{subfigure}[t]{0.35\linewidth}
 \centering
 \includegraphics[width=\linewidth]{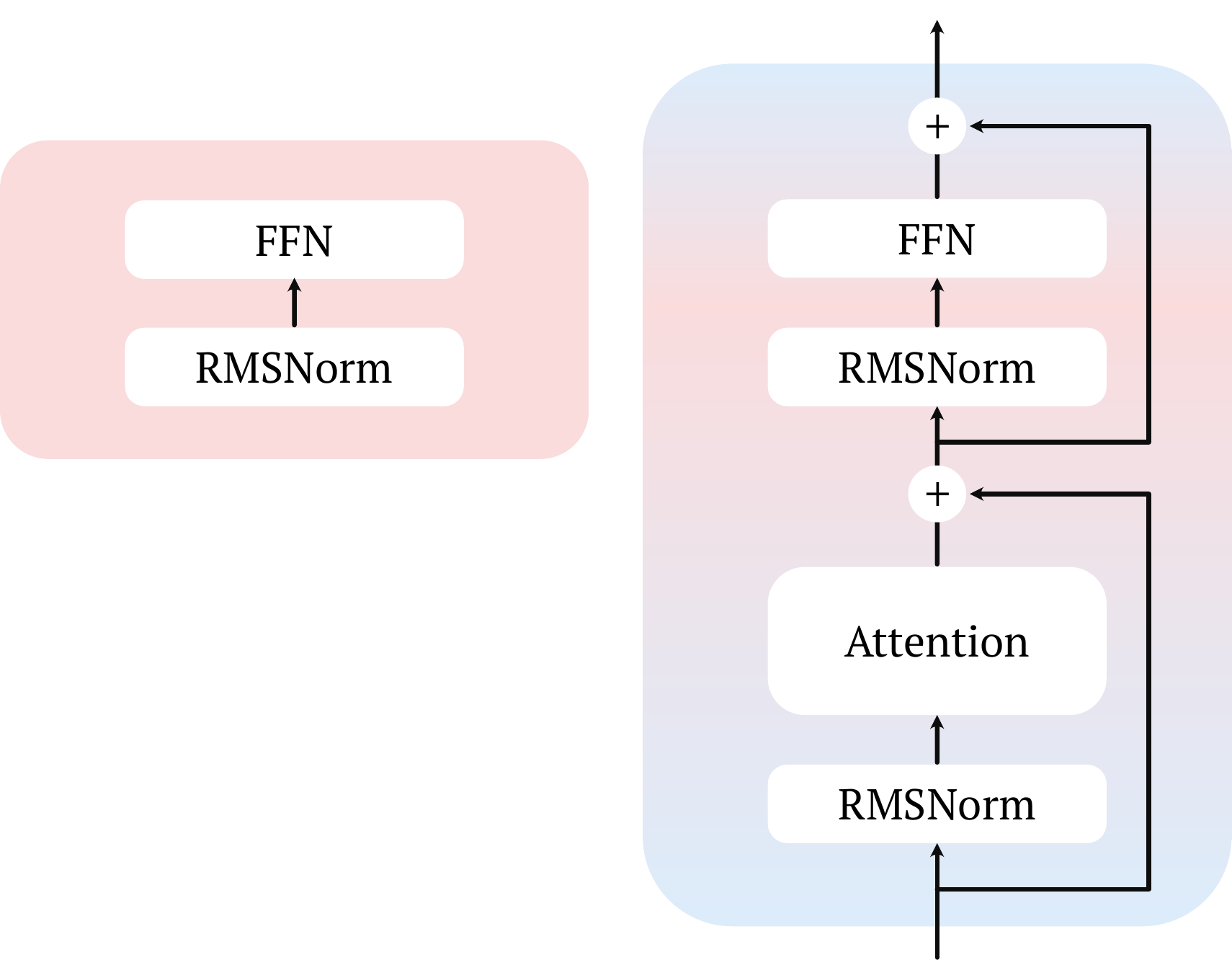}
 \caption{Visual FFN branch}
 \end{subfigure}\hspace{0.08\linewidth}
 \begin{subfigure}[t]{0.35\linewidth}
 \centering
 \includegraphics[width=\linewidth]{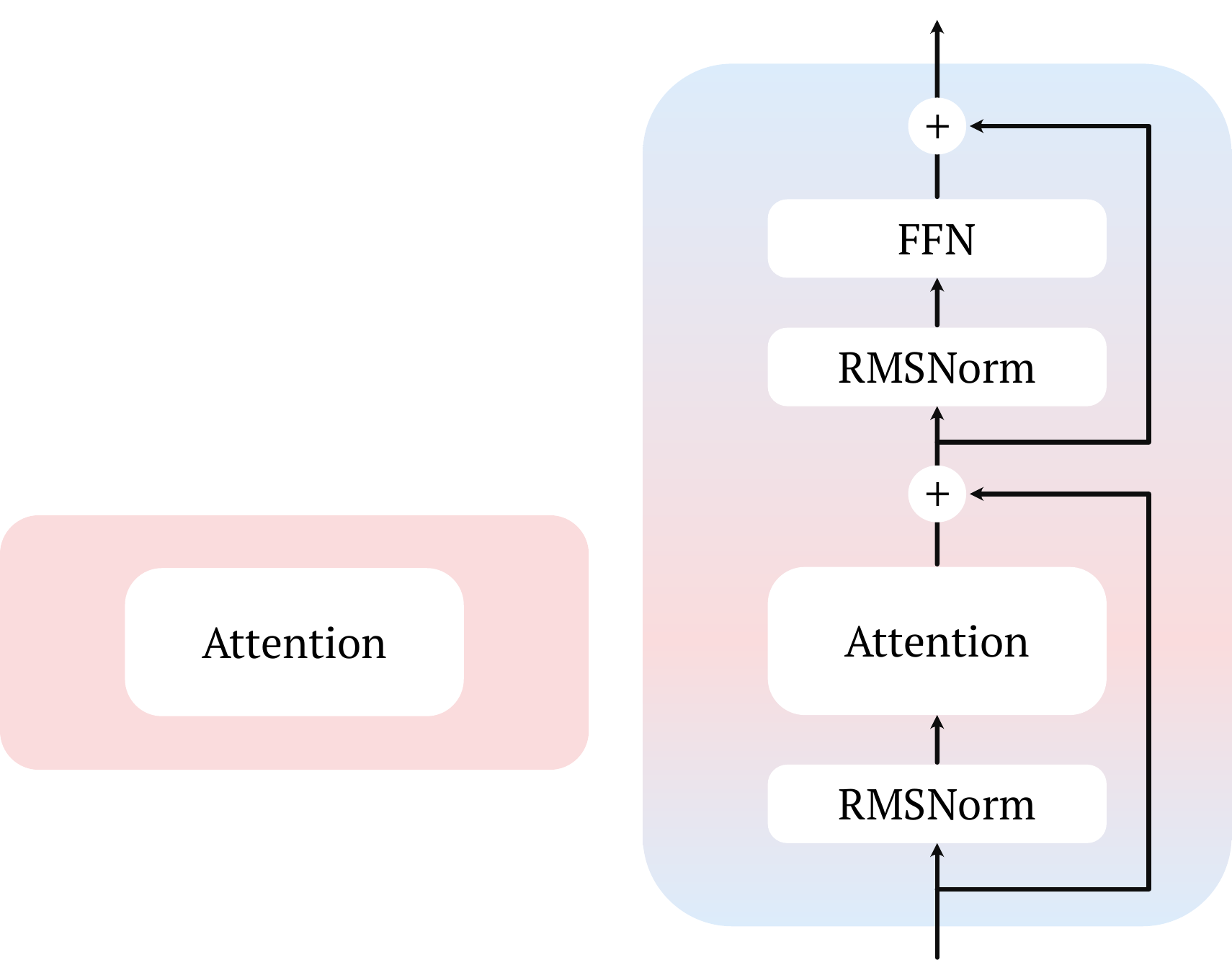}
 \caption{Visual attention branch}
 \end{subfigure}

 \caption{\textbf{Two image-specific branches within a pretrained language block.} Pink regions mark image-specific computation, and blue regions mark the language path. Blended regions indicate shared computation. Panels (a) and (b) add a visual feed-forward network (FFN) and visual attention projections, respectively, as compared in Tab.~\ref{tab:arch-space}(a). Plus signs denote residual additions.}
 \label{fig:injection-paradigms}
 \vspace{-6pt} %
\end{figure}

We first ask which parameters of the language model can learn visual features while preserving pretrained language ability. Unfreezing all parameters of the language model during visual distillation gives the strongest visual features, with $80.29\%$ ImageNet accuracy, but severely degrades language ability. WikiText-2 negative log-likelihood (NLL) rises from $3.17$ to $12.48$ (Appendix~\ref{app:language-preservation}). This degradation is consistent with catastrophic forgetting~\citep{zhai2023investigating}. We therefore freeze the text weights and add a \emph{visual branch}, a set of parameters used only by image tokens (Fig.~\ref{fig:injection-paradigms}). The branch spans every layer of the language model, leaving the depth of visual encoding to be learned. We compare an image-specific feed-forward network (visual FFN) with image-specific attention projections (visual attention), initializing each from the matching language weights or at random. We evaluate ImageNet classification, ADE20K semantic segmentation~\citep{zhou2018semantic} and COCO image-text retrieval~\citep{lin2014microsoft}. Appendix~\ref{app:distill-setup} gives the training setup and the evaluation metrics.

\subsection{Setup and metrics}
\label{app:distill-setup}
Visual feature distillation uses a Qwen3-0.6B language model and a SigLIP2 NaFlex teacher~\citep{tschannen2025siglip}. The standard run uses four H200 GPUs, global batch size 1,024, 12,520 optimizer steps, and seed 42. This corresponds to approximately 12.8M image presentations. The image-specific branch copies the corresponding language weights or uses random initialization, while the text path retains its pretrained weights. The default objective is $0.9\mathcal{L}_{\mathrm{cos}}+0.1\mathcal{L}_{\mathrm{SmoothL1}}$. Initialization comparisons use final-layer supervision. The visual attention loss comparison fixes intermediate supervision weight at $0.2$. Appendix~\ref{app:intermediate-supervision} varies that weight separately.

ImageNet classification uses top-1 accuracy. ADE20K semantic segmentation uses mean intersection over union (mIoU), and COCO image-text retrieval uses recall at 1 (R@1). The visual FFN shares the language attention projections. With visual attention, image keys and values come from the visual branch, while the attention output at text positions passes through the language output projection.

\subsection{Branch type and initialization}

\begin{table}[htbp]
\centering
\caption{\textbf{Visual feature distillation.} Each block changes one factor and evaluates the image tokens of the final layer. All values are percentages, and bold pink values mark the best value within each block. (a) Branch type and initialization, with final-layer supervision. (b) Distillation loss for the language-initialized visual attention branch, with intermediate-layer supervision weight $0.2$. (c) Data distribution for the language-initialized visual FFN under a 12.8M-image budget. Its ImageNet row is the same run as the corresponding row in (a). COCO columns report retrieval R@1.}
\label{tab:arch-space}
\label{tab:loss-ablation}
\label{tab:data-diversity}
\begin{papertable}
\footnotesize
\maintablerows
\setlength{\tabcolsep}{3pt}%
\setlength{\aboverulesep}{0.4ex}\setlength{\belowrulesep}{0.45ex}%
\begin{tabularx}{\linewidth}{@{}Yrrrr@{}}
\toprule
 & \textbf{ImageNet} & \textbf{ADE20K} & \multicolumn{2}{c@{}}{\textbf{COCO R@1}} \\
\cmidrule(l){4-5}
\textbf{Setting} & \subhead{top-1} & \subhead{mIoU} & \subhead{I$\to$T} & \subhead{T$\to$I} \\
\midrule
\tablegrouprow{groupa}{5}{(a) Visual branch and initialization}
Attention, language init. & \bestcell{69.52} & \bestcell{27.81} & \bestcell{43.22} & \bestcell{34.48} \\
Attention, random init. & 67.20 & 25.03 & 41.34 & 32.36 \\
FFN, language init. & 68.61 & 26.34 & 42.86 & 33.52 \\
FFN, random init. & 66.17 & 23.89 & 38.72 & 31.11 \\
\midrule
\tablegrouprow{groupb}{5}{(b) Distillation loss}
Cosine & \bestcell{70.28} & \bestcell{27.39} & 44.96 & 35.74 \\
$0.9$ cosine $+$ $0.1$ SmoothL1 & 70.15 & 27.37 & \bestcell{45.18} & \bestcell{35.85} \\
$0.9$ cosine $+$ $0.1$ MSE & 66.72 & 24.68 & 40.92 & 32.41 \\
Standardized MSE & 66.68 & 24.79 & 39.40 & 31.64 \\
MSE & 57.73 & 20.40 & 31.10 & 24.56 \\
\midrule
\tablegrouprow{groupc}{5}{(c) Data distribution}
ImageNet-1K & \bestcell{68.61} & 26.34 & 42.86 & 33.52 \\
CC12M & 59.78 & 29.93 & 44.46 & 35.14 \\
DCVLM-Baseline & 49.25 & 24.53 & 42.16 & 33.98 \\
All three mixed & 66.39 & \bestcell{30.75} & \bestcell{48.28} & \bestcell{39.29} \\
\bottomrule
\end{tabularx}
\end{papertable}
\end{table}

\paragraph{Visual attention outperforms visual FFN.}
Visual attention outperforms visual FFN on all evaluated metrics under both initialization settings (Tab.~\ref{tab:arch-space}a), while training fewer parameters ($178$M compared with $266$M). With language initialization, it reaches $69.52\%$ ImageNet accuracy compared with $68.61\%$ for visual FFN, and also performs better on segmentation and retrieval. Initializing from language weights improves every metric for both branches, providing a useful starting point for visual learning~\citep{luo2025monointernvl}. Visual attention also lets us study the connection to language by changing the image keys and values separately from the text output projection. We use it for all controlled models in the main text.

\subsection{Distillation objective and data distribution}
\label{subsec:loss-formulations}
\label{subsec:dataset-diversity}
\label{subsec:layerwise-sweep}

\paragraph{Feature supervision.}
Drawing on prior work on feature distillation of vision encoders~\citep{miles2024understanding,ranzinger2024phis}, we compare cosine, MSE and mixed objectives, including SmoothL1 and standardized-MSE variants (Tab.~\ref{tab:arch-space}b). Cosine loss gives the best ImageNet accuracy, while cosine with a small SmoothL1 term gives the best retrieval results. Appendix~\ref{app:loss-math} defines the losses, and Appendix~\ref{app:intermediate-supervision} reports the intermediate-layer supervision experiments.

\paragraph{Data distribution.}
We also vary the training data distribution, holding the 12.8M-image budget fixed (Tab.~\ref{tab:arch-space}c). Alongside ImageNet-1K, we choose CC12M for its broader coverage of visual concepts~\citep{changpinyo2021conceptual} and DCVLM-Baseline for exposure to images containing text, including OCR and document data~\citep{farina2026datacompvlm}. We compare each source with a mixture of all three. The mixture gives the best segmentation and retrieval, while ImageNet alone gives the best ImageNet accuracy, benefiting from the match between training and evaluation distributions. Data diversity thus helps visual representations transfer beyond ImageNet classification.

\section{Distillation objectives}
\label{app:loss-math}

Let $s=z_s\Pi\in\mathbb{R}^{D_t}$ be a projected student feature and $t\in\mathbb{R}^{D_t}$ the corresponding teacher feature. For each matched image patch, the objectives are
\begin{align}
\mathcal{L}_{\mathrm{cos}}(s,t)&=1-\frac{\langle s,t\rangle}{\|s\|_2\|t\|_2},\\
\mathcal{L}_{\mathrm{MSE}}(s,t)&=\frac{1}{D_t}\sum_k(s_k-t_k)^2,\\
\mathcal{L}_{\mathrm{SmoothL1}}(s,t)&=\frac{1}{D_t}\sum_k\rho_\beta(s_k-t_k),
\end{align}
where $\beta=0.001$ and
\begin{equation}
\rho_\beta(u)=\begin{cases}u^2/(2\beta),&|u|<\beta,\\|u|-\beta/2,&\text{otherwise}.\end{cases}
\end{equation}
Losses are averaged over valid image patches. For online-standardized MSE, channel statistics are tracked during training and feature errors are measured in standardized coordinates. The loss comparison holds the architecture and intermediate-layer supervision fixed. Cosine alignment matches student and teacher feature directions.

\section{Intermediate-layer supervision}
\label{app:intermediate-supervision}

\begin{figure}[t]
 \centering
 \includegraphics[width=\linewidth]{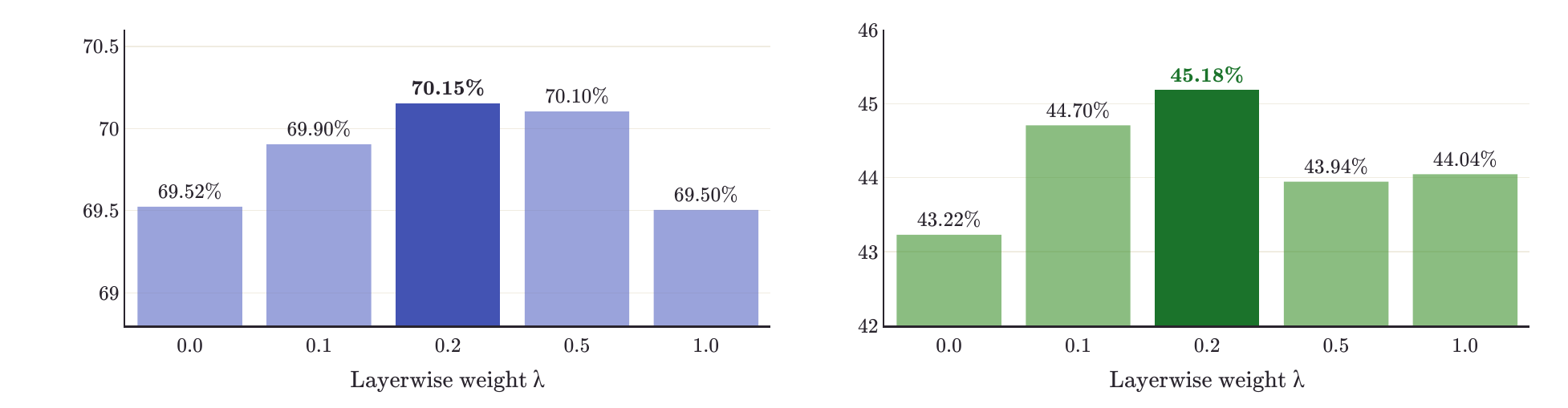}
 \par\nointerlineskip
 \hspace*{0.080000\linewidth}%
 \begin{subfigure}[t]{0.411636\linewidth}
 \caption{ImageNet top-1 (\%)}
 \end{subfigure}\hspace{0.072727\linewidth}%
 \begin{subfigure}[t]{0.411636\linewidth}
 \caption{COCO I\textrightarrow{}T R@1 (\%)}
 \end{subfigure}\hspace*{0.024000\linewidth}
 \par\vspace{6pt}
 \includegraphics[width=\linewidth]{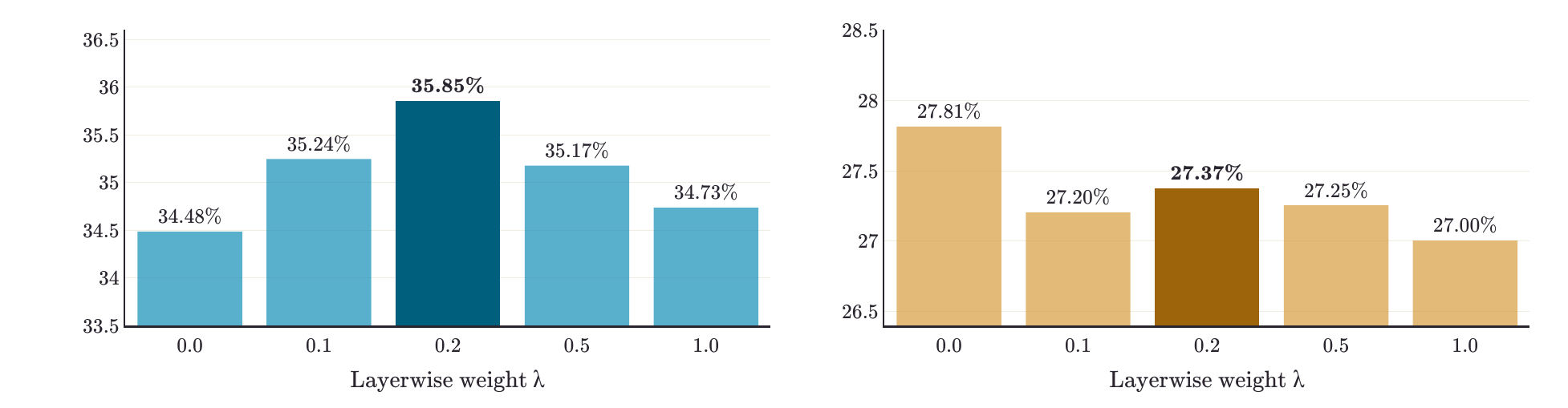}
 \par\nointerlineskip
 \hspace*{0.080000\linewidth}%
 \begin{subfigure}[t]{0.411636\linewidth}
 \caption{COCO T\textrightarrow{}I R@1 (\%)}
 \end{subfigure}\hspace{0.072727\linewidth}%
 \begin{subfigure}[t]{0.411636\linewidth}
 \caption{ADE20K mIoU (\%)}
 \end{subfigure}\hspace*{0.024000\linewidth}
 \caption{\textbf{Intermediate-layer supervision weight sweep.} A moderate weight of $\lambda=0.2$ gives the best ImageNet and COCO retrieval values in this sweep, while final-only supervision remains best on ADE20K. Dark bars mark $\lambda=0.2$, and the y-axes do not start at zero. The differences between $\lambda=0.1$, $0.2$ and $0.5$ are small.}
 \label{fig:layerwise-sweep}
\end{figure}

These are ablations of the distillation stage. The distillation of the main experiments supervises only the final layer.
We hold the visual attention architecture and combined cosine and SmoothL1 objective fixed, and vary the weight of the mean intermediate-layer loss. Fig.~\ref{fig:layerwise-sweep} shows the trade-off across classification, segmentation, and retrieval. The final-layer loss has unit weight throughout.

\section{Language ability after visual distillation}
\label{app:language-preservation}

We evaluate the text decoder and final normalization from the original fully distilled model, attached to the base Qwen3-0.6B embeddings and tied language head. The patch connector, visual branch and distillation readout are excluded. Its image tokens reach $80.29\%$ ImageNet top-1 accuracy under the evaluation of Tab.~\ref{tab:arch-space}. This is the original fully distilled checkpoint at step 12,520.

WikiText-2~\citep{merity2016pointer} uses the full test split with non-overlapping 1,024-token windows, scoring 298,646 tokens. We evaluate all 10,042 HellaSwag~\citep{zellers2019hellaswag} validation examples, 2,376 ARC-Easy~\citep{clark2018think} test examples and 1,838 PIQA~\citep{bisk2019piqa} validation examples. Multiple-choice answers are ranked by mean token log-likelihood. Tab.~\ref{tab:language-preservation} reports this fixed diagnostic protocol. All 309 effective text-route tensors in the visual attention distilled model match the base model bitwise, leaving its text-only function unchanged.

\begin{table}[htbp]
\centering
\caption{\textbf{Full visual distillation changes the pretrained language function.} Task scores are percentages under the protocol above.}
\label{tab:language-preservation}
\begin{papertable}
\begin{tabularx}{\linewidth}{Yrrrrr}
\toprule
Model & WikiText NLL & Perplexity & HellaSwag & ARC-Easy & PIQA \\
\midrule
Base Qwen3-0.6B & 3.17 & 23.9 & 44.8 & 50.0 & 65.9 \\
Full distillation & 12.48 & 262{,}627.9 & 24.8 & 23.3 & 50.2 \\
\bottomrule
\end{tabularx}
\end{papertable}
\end{table}

\section{Caption training and evaluation}
\label{app:caption-eval}
\label{app:downstream-benchmarks}

\paragraph{Caption training.}
All controlled models in Secs.~\ref{sec:building} to~\ref{sec:handoff} are trained on the same pool of 7,046,382 image-caption pairs with long captions (about 490 words on average), in the same order.
The pool is a subset of MetaCLIP~\citep{xu2023demystifying}, recaptioned with GPT-5.6.
Training runs for 22,667 optimizer steps, about 1.3M image presentations, with AdamW~\citep{loshchilov2017decoupled}, a cosine schedule, learning rate $2\times10^{-5}$ and zero weight decay.
All weights are updated.
The loss is the caption cross-entropy at text positions; image positions carry no loss.
Images use the NaFlex preprocessing of the teacher, with $16$-pixel patches and at most 256 patches per image.

\paragraph{Encoder-based models.}
The encoder-based model runs the distilled visual layers of the native model on the image alone, as a separate 28-layer encoder.
A two-layer MLP connector maps its output to the first layer of the language model. The image tokens then pass through the language layers with the language model's own weights.
As an upper reference, we also replace this separate encoder with the pretrained SigLIP2 encoder itself.
This model reaches a caption NLL of $4.196$, against $4.334$ for the encoder-based model built from the distilled layers.
In a separate CAPEval batch, it reaches $61.6$ coverage and $69.4$ precision.

\paragraph{Caption NLL.}
We score 1,000 images of the COCO Karpathy validation split~\citep{karpathy2014deep} (val2014 images), the first 1,000 by COCO image id, each with its first reference caption.
For images $I_n$ with reference captions $Y_n=(y_{n,1},\dots,y_{n,T_n})$, the caption negative log-likelihood pools all scored tokens:
\begin{equation}
\operatorname{NLL}=-\frac{1}{|\mathcal{T}|}\sum_{(n,t)\in\mathcal{T}}\log p(y_{n,t}\mid I_n,y_{n,<t}),
\end{equation}
where $\mathcal{T}$ indexes the scored tokens of all captions.
The \emph{caption perplexity} of the main text is $\exp(\operatorname{NLL})$, so a caption NLL of $4.674$ corresponds to a perplexity of $107.1$.
The appendix reports caption NLL in nats per token, because paired differences and their confidence intervals are computed on this scale.
We score every caption token except the end-of-sequence token and the final caption token, which is a period in $72\%$ of the reference captions and mostly reflects when a model expects a caption to end.
With the final caption token included, the native and the encoder-based model score $4.863$ and $4.566$, a difference of $0.297$ nats.

\paragraph{Change in caption NLL.}
For a model $M$, we report
\begin{equation}
\Delta\mathrm{NLL}(M)=\operatorname{NLL}_{M}-\operatorname{NLL}_{\mathrm{native}},
\end{equation}
computed on the same images and tokens as the native model, so that negative values are improvements.
The encoder-based model has $\Delta\mathrm{NLL}=-0.340$.
Differences are computed before rounding and can therefore deviate by $0.001$ from the difference of two rounded NLL values.

\paragraph{CAPEval.}
We follow the CAPEval checklist protocol~\citep{liu2026capeval} on 300 images.
For each generated caption, a judge labels every item of a reference checklist as correctly described, incorrectly described or not mentioned.
With counts $N_{\mathrm{yes}}$, $N_{\mathrm{no}}$ and $N_{\mathrm{nm}}$,
\begin{equation}
\mathrm{Coverage}=100\,\frac{N_{\mathrm{yes}}+N_{\mathrm{no}}}{N_{\mathrm{yes}}+N_{\mathrm{no}}+N_{\mathrm{nm}}},
\qquad
\mathrm{Precision}=100\,\frac{N_{\mathrm{yes}}}{N_{\mathrm{yes}}+N_{\mathrm{no}}}.
\end{equation}
We use the official prompt, parser and aggregation, and replace the original Qwen2.5-72B-Instruct text judge with GPT-5.4 (\texttt{gpt-5.4-2026-03-05}), queried with its default sampling settings.
Each set of captions in Tab.~\ref{tab:scores-of-record} is judged three times.
Tab.~\ref{tab:scores-of-record} reports the first judge pass of every model, all from one evaluation batch, so that every difference between models is paired.
Judging the same captions again moves coverage and precision by about one point (by $0.2$ to $3.2$ points across ten models, with a median of $0.8$ for precision), so we interpret only larger differences.
Captions are decoded greedily.
Because greedy decoding of long captions can diverge after small numerical differences, we compare CAPEval scores only between models evaluated in the same batch.
Four ablation models were scored in later batches (Tab.~\ref{tab:ablation-capeval}).
Each of these batches rescored its reference model, whose scores moved by about a point between batches.
For these four models, we therefore report only the paired difference to the reference of the same batch and do not list their scores beside those of Tab.~\ref{tab:scores-of-record}.

\paragraph{Probes on controlled models.}
Probes in Sec.~\ref{sec:reading} are nearest-class-mean classifiers on a 100-class subset of ImageNet and have no trained parameters.
The image alone is passed through the model, and each image is represented by the mean of its image-token states after the final RMSNorm~\citep{zhang2019root} of a layer.
These vectors are centered with the mean of the training images and normalized to unit length.
Class means come from 50 training images per class (5,000 images), and we report top-1 accuracy on a fixed set of 5,000 validation images.
All reported accuracies are measured at the last layer (layer 28).
The native model trained without distillation reaches $26.0\%$, and the distilled visual layers reach $87.9\%$ before caption training.
After caption training, the native model reaches $38.4\%$, and the native model with an additional output projection (Sec.~\ref{sec:reading}) reaches $72.3\%$.
The last layer of the separate encoder of the encoder-based model reaches $75.1\%$ after caption training.
They differ from the attentive ImageNet-1K probes of Appendix~\ref{app:attentive-probe-details}, and the two sets of accuracies are not comparable.

\paragraph{SugarCrepe and POPE.}
SugarCrepe~\citep{hsieh2023sugarcrepe} pairs each image with a correct caption and a hard negative that differs in one object, attribute or relation.
We report how often a model assigns the correct caption the higher likelihood.
POPE~\citep{li2023evaluating} asks yes-or-no questions about the presence of objects.
We rewrite each question as a statement $s$, such as ``The image shows a dog.'', and score it by its log-likelihood $\log p(s\mid I)$ given the image.
We report the area under the ROC curve (AUROC) that separates present from absent objects.
As for caption NLL, we drop the closing period of every caption and statement before scoring both benchmarks.

\paragraph{Statistics.}
Confidence intervals come from a paired bootstrap over evaluation images with 10,000 resamples.
The intervals cover the sampling of images but not training noise.
Caption NLL is scored one image at a time with deterministic attention and is reproduced bit for bit across compute clusters.
The same holds for the nearest-class-mean probes and for the NLL on long ReCap-256 captions, scored in fp32 (Appendix~\ref{app:two-pass-details}).
POPE and SugarCrepe are scored in batches in bf16, which can flip borderline items between runs.
Repeating the evaluation of the encoder-based model flips 18 of 7,511 SugarCrepe decisions and changes its accuracy by $0.0003$.

\section{Scores of record}
\label{app:scores-of-record}

Tab.~\ref{tab:scores-of-record} lists the main controlled models with the scores of one evaluation run.
The main text quotes these numbers wherever a model appears.
A 1.7B language model shows the same direction. Scored with the final caption token included, its encoder-based model is $0.28$ nats better than its native model ($95\%$ CI $[0.25, 0.31]$).

\begin{table}[htbp]
\centering
\caption{\textbf{Scores of record.} NLL is caption NLL on 1,000 COCO images. Cov.\ and Prec.\ are CAPEval coverage and precision, POPE is the area under the ROC curve and Comp.\ is SugarCrepe accuracy, all in percent.}
\label{tab:scores-of-record}
\begin{papertable}
\begin{tabularx}{\linewidth}{Yrrrrr}
\toprule
\textbf{Model} & \textbf{NLL}\,$\downarrow$ & \textbf{Cov.} & \textbf{Prec.} & \textbf{POPE} & \textbf{Comp.} \\
\midrule
\tablegrouprow{groupa}{6}{Without distillation}
Native & 4.833 & 35.2 & 26.9 & 65.0 & 71.0 \\
 Two-pass model & 4.897 & 30.3 & 24.3 & 64.1 & 69.9 \\
 Encoder-based & 4.860 & 32.1 & 26.6 & 64.7 & 70.4 \\
\midrule
\tablegrouprow{groupb}{6}{With distillation, native}
Native & 4.674 & 41.2 & 40.3 & 70.3 & 72.1 \\
Separate softmax & 4.594 & 42.8 & 44.7 & 71.4 & 73.6 \\
Same projections, joint softmax & 4.628 & 42.1 & 44.5 & 71.1 & 72.5 \\
Additional output projection & 4.646 & 44.6 & 42.6 & -- & -- \\
\midrule
\tablegrouprow{groupc}{6}{With distillation, two-pass model}
 Two-pass model & 4.353 & 44.4 & 48.9 & 72.1 & 75.7 \\
Separate softmax in the language layers & 4.579 & 44.7 & 45.2 & 70.7 & 73.9 \\
\midrule
 Encoder-based & 4.334 & 45.2 & 47.2 & 72.2 & 75.2 \\
\bottomrule
\end{tabularx}
\end{papertable}
\end{table}

\section{Variants of reading}
\label{app:reader-variants}

\begin{figure*}[t]
\centering
\includegraphics[width=0.9\linewidth]{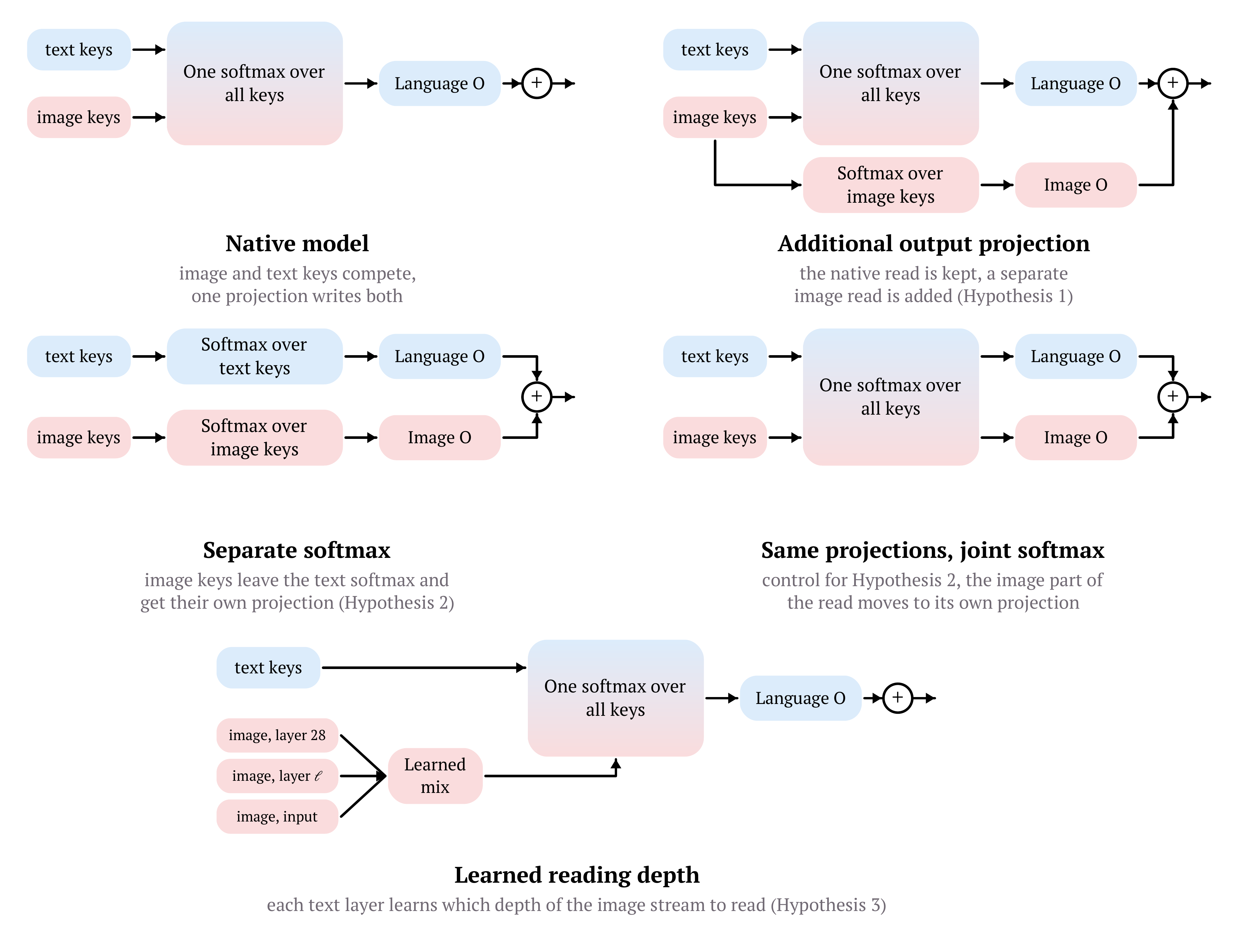}
\caption{\textbf{How a text token reads in one layer, in the native model and in the variants of Sec.~\ref{sec:reading}.}
Pink marks image-specific parts and blue the language parts.
A softmax over all keys is shaded from blue to pink.
$O$ denotes an output projection, and the circle adds the result to the state of the text token.}
\label{fig:reading-hypotheses}
\end{figure*}

All variants start from the distilled native language model and are trained with the recipe of Appendix~\ref{app:caption-eval}.
In the native model, a text token attends over image and text keys in one softmax, and the attended values pass through the language output projection.
Fig.~\ref{fig:reading-hypotheses} illustrates the native model and each variant.

\paragraph{What the variants test.}
What a text token reads from the image depends on the features of the image tokens, the attention weights it gives them and the depth they come from.
Each hypothesis of Sec.~\ref{sec:reading} concerns one of the three, and direct measurements show that its variant has the intended effect.
If a hypothesis explained the gap, its variant would come close to the encoder-based model, but none does.

\paragraph{Notation.}
For a text query, let $t$ and $i$ be the attention outputs obtained by normalizing over the text keys only and over the image keys only.
Let $\alpha_T$ and $\alpha_I=1-\alpha_T$ be the attention mass that the joint softmax assigns to the text and the image keys.
With the language output projection $O$, the native model computes $O(\alpha_T t+\alpha_I i)$.
The variants add a second output projection $W_O$ of the same shape, with 58.7M parameters.

\paragraph{Additional output projection.}
The native read is kept, and the separately normalized image read is written through the new projection in addition: $O(\alpha_T t+\alpha_I i)+W_O(i)$.

\paragraph{Separate softmax.}
Image keys are removed from the softmax of text queries, and the image read is written through its own projection: $O(t)+W_O(i)$.
A further variant computes the image keys and values with the language projections instead of the visual branch.
It does no better ($-0.071$ against $-0.080$ nats), so language projections at the moment of reading do not replace language processing.
We measure the image's contribution to the text update as the L2 norm of the image part of the read after the output projection.
It excludes the sink at position 0 and is taken relative to the norm of the attention input.
On long captions from the training distribution (ReCap-256), this contribution shrinks $7.9$-fold in the native model between the first 16 caption tokens and tokens beyond the 256th (from $0.0553$ to $0.0070$).
With the separate softmax, it shrinks $1.5$-fold.
Measured as the share of attention on image keys instead, the ratios are $7.7$ and $1.2$.
For the separate softmax, this share is computed from the joint softmax that the variant does not use.
Tab.~\ref{tab:message-decay} gives the same measurement for the other models.
The two-pass model shrinks the contribution about as little as the encoder-based model ($3.6$-fold against $3.5$-fold), so encoding the image before text reads it already removes most of the decay.
A separate softmax removes most of the rest, both in the native model and in the language layers of the two-pass model.
The measurement uses the 64 long captions of one ReCap-256 shard ($39{,}758$ text queries) and scores in bf16.
Its NLL therefore differs slightly from the fp32 ReCap-256 scores elsewhere in the appendix.

\begin{table}[htbp]
\centering
\caption{\textbf{Decay of the image's contribution over the caption.} Ratio of the image's contribution in the first 16 caption tokens to that beyond the 256th token, on long ReCap-256 captions; larger values mean that the image fades more as the caption grows.}
\label{tab:message-decay}
\begin{papertable}
\begin{tabularx}{\linewidth}{Yr}
\toprule
\textbf{Model} & \textbf{Decay} \\
\midrule
Native & $7.92\times$ \\
Separate softmax & $1.46\times$ \\
\midrule
 Two-pass model & $3.57\times$ \\
Separate softmax in the language layers & $1.74\times$ \\
\midrule
 Encoder-based & $3.45\times$ \\
\bottomrule
\end{tabularx}
\end{papertable}
\end{table}

\paragraph{Same projections, joint softmax.}
This control keeps the attention mass of the joint softmax and only moves the image part of the read to its own projection: $O(\alpha_T t)+W_O(\alpha_I i)$.
It differs from the separate-softmax variant in the weights $\alpha$ alone.
It is $0.047$ nats better than the native model ($95\%$ CI $[0.030, 0.063]$), and the separate softmax is a further $0.034$ nats better ($[0.017, 0.051]$).
It is also $0.019$ nats better than the additional output projection ($[0.003, 0.034]$), which adds the same parameters but leaves the image part of the read in the language projection.

\paragraph{Learned reading depth.}
Each text layer holds a learned weighting over the image-token states of all 29 depths (the input and the 28 layers).
It attends to the weighted combination instead of the states of its own layer.
After training, the weights of text layers 4 to 16 peak at depths 14 to 24, and no layer puts its peak on the final layer.

\paragraph{Controls.}
Tab.~\ref{tab:reader-controls} lists the variants that change the projections, the softmax or the scale of the read. The learned reading depth changes caption NLL by $-0.016$ (Appendix~\ref{app:two-pass-details}).
Learning one scale per attention head for the image update (448 parameters) does not change caption NLL, so the image update is not simply too small. This variant computes $O(\alpha_T t+\alpha_I i+g\odot i)$, where $g$ holds the per-head scales, is initialized at zero and is trained with a ten times larger learning rate.
Giving the additional read of the image its own key and value projections, initialized from the language ones, in addition to its output projection does not help either.

\begin{table}[htbp]
\centering
\caption{\textbf{Variants of the projections, softmax and scale of reading.} $\Delta$NLL is the change in caption NLL relative to the native model, in nats; the encoder-based model has $-0.340$.}
\label{tab:reader-controls}
\begin{papertable}
\begin{tabularx}{\linewidth}{Yrr}
\toprule
\textbf{Variant} & \textbf{Added parameters} & \textbf{$\Delta$NLL}\,$\downarrow$ \\
\midrule
Learned scale of the image update & 448 & $+0.004$ \\
Additional output projection & 58.7M & $-0.028$ \\
Additional key, value and output projections & 117.5M & $-0.003$ \\
Separate softmax & 58.7M & $-0.080$ \\
Same projections, joint softmax & 58.7M & $-0.047$ \\
Separate softmax, language keys and values & 58.7M & $-0.071$ \\
\bottomrule
\end{tabularx}
\end{papertable}
\end{table}

\section{ Two-pass model }
\label{app:two-pass-details}

\paragraph{Forward computation.}
The two-pass model, the shared-weight encoder-based model of Sec.~\ref{subsec:two-pass}, uses the language model as its own encoder.
 In the first pass, the language model runs on the image patches alone.
Image tokens use the visual branch in every layer and attend to each other in both directions, as in the native model.
The final-layer image tokens are rescaled and placed at the start of the input sequence of the same language model, followed by the text.
There, the image tokens use the language query, key, value and output projections, 1D rotary positions~\citep{su2021roformer} and causal attention, like text tokens, and they enter at layer 1.
Between the two passes, each final-layer image token is rescaled to the root mean square of its own input token to the first layer.
A residual GELU~\citep{hendrycks2016gaussian} connector with a zero-initialized output, applied to the RMS-normalized tokens, then adapts it.
The connector has 2.10M parameters, or 2.2M including $0.07$M of RMSNorm gains of the distillation teacher. There is no readout layer.
Because the output layer of the connector starts at zero, a newly initialized model computes exactly the rescaled tokens.
We also trained a pair of models with an additional single-pass caption loss and a distillation term between the two passes.
In this pair, adding the second pass's own RMSNorm gains together with this connector left caption NLL unchanged ($+0.002$ nats, $95\%$ CI $[-0.003, +0.007]$).

The encoder-based model differs in three ways.
Its encoder uses the feed-forward layers of the language model but has its own norms.
A readout layer maps its output from 1024 to 1152 dimensions.
A non-residual, randomly initialized connector maps it back through two layers of width 1024 (2.23M parameters in total), without rescaling.

\paragraph{Training.}
The two-pass model is trained with the caption cross-entropy at the output of the language layers.

\paragraph{Long captions.}
On long captions from the training distribution (ReCap-256, scored in fp32), caption NLL is $1.394$ for the native model and $1.364$ for both the encoder-based and the two-pass model.
The native model thus trails by $0.030$ nats per token on these captions.
These captions are long, so a per-token average spreads the gap over many tokens that need little of the image.
CAPEval instead judges whole generated captions, and there the native model trails the encoder-based model by $6.9$ points in precision (Tab.~\ref{tab:scores-of-record}).
A separate softmax in the language layers lowers the NLL of the two-pass model on these captions to $1.359$ ($-0.005$ nats, $95\%$ CI $[-0.006, -0.003]$), although on COCO it costs $0.226$ nats.

\paragraph{Compute.}
The two-pass model spends $457$ GFLOPs on the image, against $458$ GFLOPs in the encoder-based model.
Processing the image before generation takes $1.7$ times as long as in the native model.

\paragraph{Reading earlier layers of the encoder.}
In the test of Sec.~\ref{subsec:encoding-depth}, the language layers receive the image tokens of encoder layer $d$.
A ridge-regression map, fitted on images without labels, maps them to the space of the final-layer tokens.
Its held-out $R^2$ is $0.27$, $0.49$, $0.67$ and $0.82$ for $d=7$, $14$, $20$ and $24$.
On the two-pass model, $\Delta$NLL is $+0.076$, $-0.209$, $-0.334$ and $-0.389$ for $d=7$, $14$, $20$ and $24$ ($95\%$ CI $[+0.035, +0.118]$, $[-0.238, -0.180]$, $[-0.362, -0.306]$ and $[-0.418, -0.360]$), against $-0.322$ for the unchanged model ($d=28$).
Relative to the unchanged model, $d=14$ is $0.113$ nats worse ($[0.093, 0.133]$), $d=20$ is not distinguishable from it ($-0.012$, $[-0.026, +0.001]$), and $d=24$ is $0.067$ nats better ($[0.058, 0.076]$).
Without the map, caption NLL is $4.30$, $3.62$, $2.60$ and $2.50$ nats worse than with the final layer for $d=7$, $14$, $20$ and $24$, far worse than the native model.

\begin{table}[htbp]
\centering
\caption{\textbf{Variants of the two-pass model.} $\Delta$NLL is the change in caption NLL relative to the native model with distillation, with a $95\%$ confidence interval where one was computed. Columns as in Tab.~\ref{tab:scores-of-record}.}
\label{tab:two-pass-variants}
\begin{papertable}
\begin{tabularx}{\linewidth}{Yrrrr}
\toprule
\textbf{Model} & \textbf{NLL}\,$\downarrow$ & \textbf{$\Delta$NLL}\,$\downarrow$ & \textbf{POPE} & \textbf{Comp.} \\
\midrule
 Two-pass model & 4.353 & $-0.322$ $[-0.351, -0.291]$ & 72.1 & 75.7 \\
No reading in layers 1 to 14 & 4.494 & $-0.180$ & 72.4 & 75.0 \\
Image enters at layer 15 & 4.610 & $-0.064$ & 72.8 & 73.3 \\
Three encoding passes & 4.354 & $-0.320$ & 72.1 & 75.7 \\
Separate softmax in the language layers & 4.579 & $-0.095$ & 70.7 & 73.9 \\
\midrule
Native, switch at layer 15 & 4.741 & $+0.066$ $[+0.051, +0.082]$ & 69.3 & 71.1 \\
\midrule
Without distillation, native & 4.833 & & 65.0 & 71.0 \\
Without distillation, two-pass model & 4.897 & & 64.1 & 69.9 \\
\bottomrule
\end{tabularx}
\end{papertable}
\end{table}

\paragraph{Variants of the two-pass model.}
Tab.~\ref{tab:two-pass-variants} lists the models of Secs.~\ref{subsec:handoff-controls} and~\ref{subsec:handoff-components}.
Each is trained from the same language model and with the same recipe as the two-pass model.
\emph{No reading in layers 1 to 14} masks the attention from text tokens to image tokens in the first 14 language layers, during training and evaluation. The image tokens pass through the language layers as before.
Applying the same mask to the unchanged two-pass model at evaluation only costs $0.119$ nats ($95\%$ CI $[0.088, 0.149]$), against $0.141$ for the retrained model ($[0.115, 0.167]$).
\emph{Image enters at layer 15} additionally lets the image tokens skip the language processing in these layers, so that the output of the encoder is inserted into the sequence at layer 15.
In both, one sink position stays visible to text in the lower layers.
It is the first image token of each sample, which is also the first token of the sequence and holds the attention sink~\citep{xiao2023efficient}. Replacing its content with that of another image changes NLL by less than $0.01$ nats, so it does not carry the image.
\emph{Native, switch at layer 15} is a native model in which image tokens use the visual branch in layers 1 to 14 and the language attention projections in layers 15 to 28.
This removes $88.1$M parameters. Its visual layers come from the same distillation as the other models, whose target is the final layer.
\emph{Three encoding passes} encodes the image with three passes through the language model before the pass that includes the text.
The first pass runs on the patches, and each further one runs on the output of the previous pass. Evaluated with one to five encoding passes, its NLL is $4.360$, $4.353$, $4.354$, $4.354$ and $4.353$. With one encoding pass it computes the same function as the two-pass model, but its weights come from its own training run.
\emph{Separate softmax in the language layers} gives the text tokens a separate softmax over image keys, as in Appendix~\ref{app:reader-variants}.
\emph{Without distillation} starts from a language model that was not distilled. It is compared with the native model without distillation.

Against the two-pass model, \emph{No reading in layers 1 to 14} is $0.141$ nats worse ($95\%$ CI $[0.115, 0.167]$) and \emph{Image enters at layer 15} is $0.258$ nats worse ($[0.229, 0.287]$).
The model with three encoding passes differs from the two-pass model by $0.001$ nats ($[-0.006, 0.008]$).
Without distillation, the two-pass model is $0.064$ nats worse than the native model ($[0.044, 0.085]$), whereas with distillation it is $0.322$ nats better.
The separate softmax in the language layers is $0.226$ nats worse than the plain two-pass model ($[0.198, 0.254]$).
It ends level with the native model that has the same change ($4.579$ against $4.594$).
The separate softmax thus brings both models to about the same level, helping the native model and hurting the two-pass model.

\paragraph{Generated captions of the ablation models.}
Tab.~\ref{tab:ablation-capeval} gives the CAPEval evaluation of the learned reading depth and the native model with a switch (Sec.~\ref{sec:handoff}) and of the two shortened two-pass models.
Each was scored together with its reference model, on the 300 images and with the judge of Appendix~\ref{app:caption-eval}, and the table reports the paired difference.
The $\Delta$NLL of the learned reading depth, $-0.016$ ($95\%$ CI $[-0.030, -0.003]$), is paired with the native model of Tab.~\ref{tab:scores-of-record}.
Fig.~\ref{fig:models} displays the coverage and precision of the learned reading depth by applying its paired differences ($-0.6$ and $+0.2$) to the native baseline of Tab.~\ref{tab:scores-of-record}.

\begin{table}[htbp]
\centering
\caption{\textbf{CAPEval of the ablation models, as paired differences.} $\Delta$Cov.\ and $\Delta$Prec.\ are differences in CAPEval coverage and precision to the reference model scored in the same batch, in points, with a $95\%$ confidence interval where one was computed. Only the two precision differences whose intervals exclude zero are distinguishable from it.}
\label{tab:ablation-capeval}
\begin{papertable}
\begin{tabularx}{\linewidth}{Ylrr}
\toprule
\textbf{Model} & \textbf{Reference} & \textbf{$\Delta$Cov.} & \textbf{$\Delta$Prec.} \\
\midrule
Learned reading depth & Native & $-0.6$ & $+0.2$ \\
Native, switch at layer 15 & Native & $-1.3$ $[-4.2, +1.7]$ & $-3.4$ $[-6.2, -0.5]$ \\
\midrule
No reading in layers 1 to 14 & Two-pass model & $+0.7$ $[-1.8, +3.2]$ & $-2.4$ $[-5.1, +0.1]$ \\
Image enters at layer 15 & Two-pass model & $-0.1$ $[-2.5, +2.4]$ & $-3.3$ $[-5.9, -0.8]$ \\
\bottomrule
\end{tabularx}
\end{papertable}
\end{table}

\section{Relation to concurrent work}
\label{app:concurrent}
\enlargethispage{2\baselineskip}

\citet{brown2026unbundling} study a related question in a different setting.
They train most models from scratch at language model sizes from 0.6B to 6.4B, match the total training compute of the recipes, and evaluate on visual question answering.
They also continue training a 1.7B language model that they pretrain themselves.
We start from a pretrained 0.6B language model, give it its visual layers by distillation, train on captions, and evaluate captions.

Their study varies where a fixed budget of vision-only parameters is placed, in a separate encoder or in chosen layers of the language model.
Ours keeps the visual layers, parameters and data fixed and varies how many layers encode the image and how many language layers the encoded image passes through.
The two studies therefore answer different questions.

Their conclusion that vision-only capacity need not precede multimodal fusion concerns where this capacity sits.
Their in-fusion modules are not separate layers in front of the language model.
They add vision-only attention projections and feed-forward branches to existing layers of the language model.
The outputs of these modules add to those of the shared weights, so the image tokens still pass through the language weights in every layer.
These modules match a separate encoder only when placed in the first eight of 28 layers, and the image tokens then change mostly within these layers and little afterward.
Spread over every layer or evenly across depth, they do no better than an encoder-free model.
This agrees with our conclusions.
Our visual branch replaces the language attention projections for the image tokens in every layer and is distilled toward the final layer.
Encoding therefore continues over most of the 28 layers (Sec.~\ref{subsec:encoding-depth}), and the image tokens never receive language processing (Sec.~\ref{subsec:handoff-observation}).
Their early placement finishes encoding within the lower layers while the image tokens still pass through the language weights, which is the kind of design that Sec.~\ref{sec:conclusion} suggests.

They also report that a pretrained visual prior is unnecessary when models are trained from scratch at scale.
Our setting is different. Our models start from a pretrained language model, are trained on far less data and learn to encode through distillation.

\end{document}